\documentclass[10pt,twocolumn,letterpaper]{article}

\usepackage[]{cvpr}      
\usepackage{graphicx}
\usepackage{multirow}
\usepackage{array}
\usepackage{amsmath}
\usepackage{float}
\definecolor{cvprblue}{rgb}{0.21,0.49,0.74}
\usepackage[pagebackref,breaklinks,colorlinks,allcolors=cvprblue]{hyperref}

\def\confName{CVPR}
\def\confYear{2027}

\title{Gromov–Wasserstein Geometric Flow for Whole Slide Image Prognosis Prediction}

\author{
Qiming He$^{1,2,*}$, Jialin Fan$^{3}$, Xitong Ling$^{3}$, Minxi Ouyang$^{3}$, Mingxi Fu$^{3}$,\\
Yizhi Wang$^{3}$, Xinyan Zhao$^{3}$, Xinrui Chen$^{3}$, Lianghui Zhu$^{3}$,\\
Tian Guan$^{3,*}$, Yonghong He$^{3,*}$\\
\\
$^{1}$Fuzhou University\\
$^{2}$Tsinghua Research Institute of Pearl River Delta\\
$^{3}$Tsinghua University\\
$^{*}$Corresponding authors
}

\begin{document}
\maketitle

\begin{abstract}

Multiple instance learning (MIL) is used for whole-slide image (WSI)-based prognosis prediction, aggregating patch-level morphology into patient-level outcomes. Existing methods rely on feature-based attention or similarity-based aggregation, overlooking intrinsic metric geometry and higher-order relations among morphological patterns. Recent optimal transport (OT) based methods have introduced distribution-constrained patch-to-token transport, but do not match patient-specific geometry to a shared population-level reference, leaving outcome-associated morphological variation across patients insufficiently characterized. To address this, we propose GlowSurv, a Gromov--Wasserstein geometric flow framework for WSI prognosis prediction. GlowSurv relates patient-specific morphological configurations to a shared reference geometry, enabling structural information transfer across patients. Patient--Population Geometric Coupling (PPGC) aggregates patches across multiple WSIs into patient-specific prototypes while learning shared population-level reference geometry. Building on PPGC, Gromov--Wasserstein Stochastic Transport (GWST) combines GW relational transport with feature-based entropic OT through a convex mixture to establish the geometry-aware endpoint coupling for a Schr\"odinger-Bridge-based transport process; its transport endpoints supervise Geometric Schr\"odinger Flow Matching (GeoSFM) to learn a patient-conditioned continuous geometric flow toward the shared reference. Experiments across multiple cohorts with different endpoints demonstrate that GlowSurv outperforms state-of-the-art methods, highlighting the effectiveness of population-referenced geometric modeling for WSI prognosis prediction.

\end{abstract}
    
\section{Introduction}
\label{sec:intro}

Accurate prognosis prediction from whole-slide images (WSIs) is clinically valuable for patient risk stratification, treatment selection, and outcome assessment across cancer types \cite{wang2024chief,zhang2024sclc,chen2025luad,wang2025gi,ding2025titan,zhao2026survfinder}. WSIs capture multiscale morphology, from cellular phenotypes to tissue architecture and microenvironmental organization, yet their gigapixel scale and heterogeneity complicate the identification and aggregation of spatially dispersed prognostic patterns associated with patient-level survival \cite{campanella2019clinical,lu2021clam,chen2022hipt}. Multiple instance learning (MIL) has emerged as a dominant approach, representing WSIs as bags of unlabeled patches and extending aggregation across multiple slides from the same patient for weakly supervised survival prediction \cite{lu2021clam,li2021dsmil,zhang2022dtfdmil,shao2023hvtsurv,song2025msasurv,yang2025mmsurv,ling2024agent,he2025entity, li2024dynamic}.

Early WSI-MIL approaches commonly adopted fixed, permutation-invariant pooling operators, such as max pooling or mean pooling, to summarize patch-level features into a slide-level representation \cite{campanella2019clinical,lu2021clam}. Subsequent feature-adaptive methods replaced these fixed operators with learnable aggregation: a pretrained encoder first maps each tissue patch to a feature vector, an instance-scoring module then estimates its contribution to the bag, and normalized scores are used to compute a weighted representation; representative extensions further incorporate instance-level clustering, critical-instance comparison, or hierarchical feature distillation \cite{lu2021clam,li2021dsmil,zhang2022dtfdmil,mao2025camil}. Despite their architectural variations, these methods primarily organize aggregation around the estimated importance of individual instances, rather than explicitly characterizing the intrinsic relational geometry among recurring morphological patterns.

Beyond instance-wise aggregation, prototype-based methods represent heterogeneous WSIs through prototypes constructed by clustering, Gaussian mixtures, or learnable tokens, assigning patches by feature similarity \cite{yu2023pmil,song2024panther,shi2024vilamil,xia2025lpgmil,zhao2026ptcmil}. However, similarity-based assignment lacks global allocation constraints, potentially causing unbalanced prototype utilization and inadequate representation of morphological heterogeneity. To achieve distribution-constrained assignment, optimal transport (OT) has been introduced into MIL for multimodal survival modeling, heterogeneity-aware prognosis, and cross-magnification analysis \cite{xu2023motcat,ren2025otsurv,zhu2026m2otca}. OT minimizes feature-based transport costs under marginal constraints, allowing balanced or unbalanced formulations. Nevertheless, existing OT methods optimize instance allocation or distributional correspondence without matching intrinsic pairwise geometry between patient-specific prototypes and a shared population-level reference.

Despite advances in prototype-based MIL, existing methods primarily treat morphological prototypes as feature anchors, with limited modeling of their intrinsic pairwise geometry. Conventional OT minimizes feature-based transport costs under marginal constraints without explicitly matching relational geometry between patient-specific and population-level prototypes. Consequently, transport establishes prototype correspondences without ensuring geometric consistency among their pairwise relationships. Moreover, existing approaches lack joint modeling of intra-patient morphological configurations and inter-patient population-level regularities, leaving their outcome-associated structural relationships insufficiently characterized. This limitation may hinder the capture and transfer of prognostically informative morphology across patients, constraining survival prediction accuracy and robustness.

To address these limitations, we propose GlowSurv, a Gromov--Wasserstein geometric flow framework for whole-slide image prognosis. GlowSurv formulates survival prediction as structural transport between patient-specific morphological geometry and a globally shared population-level reference. Such transport is challenging because patient-specific prototypes differ in composition and intrinsic geometry, requiring relational rather than direct feature-wise correspondence. We first introduce Patient--Population Geometric Coupling (PPGC), which aggregates patches across multiple WSIs into patient-specific prototypes while learning shared population-level reference geometry. Building on PPGC, Gromov--Wasserstein Stochastic Transport
(GWST) combines GW relational transport with feature-based
entropic OT through a convex mixture to establish a
geometry-aware endpoint coupling for Schr\"odinger-Bridge-based
transport. The resulting endpoints supervise Geometric
Schr\"odinger Flow Matching (GeoSFM), which learns continuous
patient-conditioned transport dynamics toward the shared
reference. Our main contributions are summarized as follows:

\begin{itemize}

    \item We propose GlowSurv, a Gromov--Wasserstein geometric flow framework, which formulates patient-level survival prediction as structural transport between patient-specific morphological geometry and a globally shared population-level reference. Unlike feature-centric aggregation and distributional matching, GlowSurv explicitly connects intra-patient morphological structures with inter-patient population-level regularities.

    \item We introduce Patient--Population Geometric Coupling (PPGC), which aggregates patches across multiple WSIs into patient-specific morphological prototypes while learning a globally shared reference geometry. 
The resulting prototype sets define the two metric
structures used by the subsequent Gromov--Wasserstein
transport.

    \item We develop Gromov--Wasserstein Stochastic Transport
(GWST) and Geometric Schr\"odinger Flow Matching (GeoSFM)
to integrate relational geometric transport with
feature-based entropic OT under a Schr\"odinger-Bridge-based
transport formulation. The resulting geometry-aware
endpoints supervise continuous patient-conditioned flow
matching, incorporating intrinsic pairwise geometry
into population-regularized transport dynamics.

    \item We evaluate GlowSurv on five TCGA cohorts across
OS, PFS, and DFS, together with external CPTAC cohorts.
GlowSurv achieves the highest C-index in 14 of the
15 TCGA cohort--endpoint settings and is further
assessed for cross-cohort generalization.

\end{itemize}

\section{Related Work}
\label{sec:related}

\paragraph{MIL for WSI-based Prognosis}

Routine histopathology slides provide an accessible, cost-conscious complement to molecular profiling for prognosis \cite{kather2019survival,kather2022genetic}. Given heterogeneous morphology in gigapixel-scale WSIs and patient-level outcomes, multiple instance learning (MIL) addresses weak supervision by aggregating patch features into slide- or patient-level representations \cite{yao2020deepattnmis,chen2021mcat,chen2021patchgcn,lu2021clam,shao2021transmil,jiang2023mhattnsurv}. Early approaches employed max or mean pooling \cite{campanella2019clinical,yao2020deepattnmis}, followed by attention-based aggregation in ABMIL and DeepAttnMISL \cite{ilse2018abmil,yao2020deepattnmis}, clustering constraints in CLAM, and multi-head attention in MHAttnSurv \cite{lu2021clam,jiang2023mhattnsurv}. Beyond weighted pooling, Transformer-based methods, including TransMIL and MCAT, model contextual dependencies through self-attention or co-attention, while graph-based approaches, such as Patch-GCN and ABMIL-GCN, capture spatial or topological relationships among tissue regions \cite{shao2021transmil,chen2021mcat,chen2021patchgcn,liang2023abmilgcn}.

\paragraph{Prototype- and Transport-based MIL}

Prototype-based MIL summarizes heterogeneous patch features into representative morphological patterns \cite{yu2023pmil,song2024panther,xie2025phimmil,zhao2026ptcmil}. PMIL introduces vocabulary-based prototypes, while PANTHER models patch embeddings with Gaussian mixture components \cite{yu2023pmil,song2024panther}. These methods construct representative patterns through clustering, mixture estimation, or learnable tokens, but similarity-based assignment does not explicitly regulate transport-mass allocation. Optimal transport (OT) addresses this through feature-based correspondences under marginal constraints, as demonstrated by MOTCat's OT-based co-attention between histology patches and genomic embeddings and OTSurv's heterogeneity-aware aggregation with global long-tail and local uncertainty constraints \cite{xu2023motcat,ren2025otsurv}. Nevertheless, these approaches primarily optimize feature-based correspondences or transport-mass allocation, without explicitly matching the intrinsic pairwise geometry of patient-specific morphological prototypes to a shared population-level reference geometry.

\section{Method}
\label{sec:method}

\subsection{Overview}

\begin{figure*}[t]
    \centering
	\includegraphics[width=\textwidth]{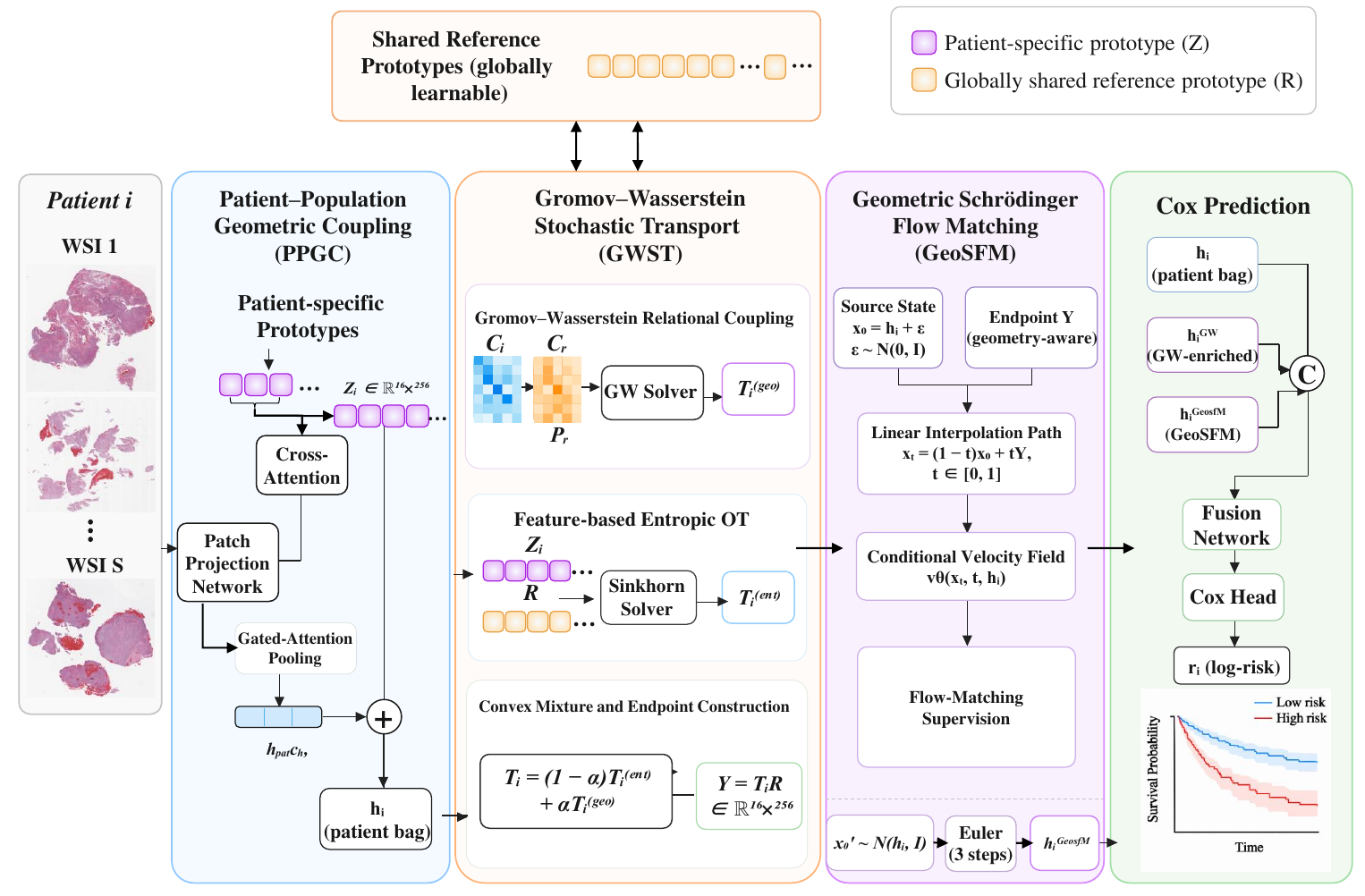}
    \caption{Overview of GlowSurv. Multi-slide patch features are jointly aggregated by the Patient--Population Geometric Coupling (PPGC) module into patient-specific morphological prototypes, which are related to globally shared reference prototypes through Gromov--Wasserstein relational transport. The resulting Gromov--Wasserstein transport plan is combined with feature-based entropic Sinkhorn transport to establish geometry-aware endpoint coupling
for Schr\"odinger-Bridge-based transport,
whose continuous patient-conditioned dynamics
are learned by Geometric Schr\"odinger Flow
Matching (GeoSFM). The resulting representation is fused with the original patient-level and Gromov--Wasserstein-enriched representations for Cox survival prediction.}
    \label{fig:glowsurv_overview}
\end{figure*}

We propose GlowSurv, a Gromov--Wasserstein geometric flow framework for WSI prognosis that transfers geometric information between patient-specific morphological prototypes and a shared population-level reference (Fig.~\ref{fig:glowsurv_overview}). Given multiple WSIs per patient, Patient--Population Geometric Coupling (PPGC) jointly projects and aggregates patches into learnable patient-specific prototypes, while gated attention produces a patient-level bag representation and shared learnable prototypes define the population reference. Gromov--Wasserstein Stochastic Transport (GWST) matches pairwise distance structures between patient and reference prototypes, producing a relational transport plan and geometry-enriched patient representation. In parallel, feature-based entropic OT computes a
Sinkhorn plan, which is combined with the GW plan
through a convex mixture to establish geometry-aware
endpoint coupling for Schr\"odinger-Bridge-based
transport. Conditioned on the patient bag
representation, Geometric Schr\"odinger Flow Matching
(GeoSFM) learns continuous transport dynamics from
a noise-perturbed patient representation toward
the coupling-weighted reference, yielding a
patient-level representation through velocity-field
integration. Finally, the bag, GW-enriched, and GeoSFM-generated representations are concatenated and fused for Cox-based survival prediction. See Appendix Sec.~\ref{sm_methods} for details.

\subsection{Problem Formulation}

Given a cohort of $B$ patients, each patient $i$ is represented by a collection of $S_i$ whole-slide images (WSIs), where each slide $s$ contains a variable number of $N_{is}$ patch-level feature vectors $\mathbf{X}_{is}=\{\mathbf{x}_{isn}\}_{n=1}^{N_{is}}$, with $\mathbf{x}_{isn}\in\mathbb{R}^{D}$. We formulate all WSIs from the same patient as a unified patient-level bag $\mathcal{X}_i=\{\mathbf{X}_{is}\}_{s=1}^{S_i}$, enabling joint characterization of morphological heterogeneity across slides while allowing both slide and patch counts to vary across patients, with padding positions excluded through slide-level and patch-level masks. Each patient is associated with a right-censored survival outcome $(\tilde{T}_i,\delta_i)$, where $\tilde{T}_i=\min(T_i,C_i)$ denotes the observed follow-up time and $\delta_i=\mathbb{I}(T_i\leq C_i)$ indicates whether the event of interest has occurred, with $T_i$ and $C_i$ representing the event and censoring times, respectively. Our objective is to learn a patient-level risk function $f_{\theta}:\mathcal{X}_i\mapsto r_i\in\mathbb{R}$ that estimates relative hazard from the aggregated morphological information and is optimized using the Cox partial likelihood \cite{cox1972regression}.

\subsection{Patient--Population Geometric Coupling}

For each patient $i$, we collect valid patch features across all WSIs into $\mathcal{X}_i=\{\mathbf{x}_{in}\}_{n=1}^{N_i}$, excluding padded positions through slide- and patch-level masks. Patch features are projected into a $d$-dimensional space as $\mathbf{h}_{in}=f_{\theta}(\mathbf{x}_{in})\in\mathbb{R}^{d}$, where $f_{\theta}$ comprises a linear transformation, GELU, dropout, and layer normalization. We introduce $P$ learnable prototype queries and compute normalized similarity-based assignments, $a_{inp}=\operatorname{softmax}_{n}\left(\operatorname{norm}(\mathbf{q}_{p})^{\top}\operatorname{norm}(\mathbf{k}_{in})/\sqrt{d}\right)$, where $\mathbf{k}_{in}=W_k\mathbf{h}_{in}$ and $\mathbf{v}_{in}=W_v\mathbf{h}_{in}$. Patient-specific prototypes are obtained by weighted aggregation:
\begin{equation}
\mathbf{z}_{ip}
=\sum_{n=1}^{N_i}a_{inp}\mathbf{v}_{in},
\qquad
\mathbf{Z}_i\in\mathbb{R}^{P\times d}.
\end{equation}
In parallel, gated-attention pooling assigns normalized weights $\beta_{in}$ to valid patches. The resulting feature is combined with the mean prototype representation as $\mathbf{h}_i=\operatorname{LN}\left(\sum_n\beta_{in}\mathbf{h}_{in}+\frac{1}{P}\sum_p\mathbf{z}_{ip}\right)$, following attention-based aggregation \cite{ilse2018abmil}.

\subsection{Patient-specific and Population-level Geometric Structures}

PPGC produces patient-specific prototypes $\mathbf{Z}_i$ and globally shared learnable reference prototypes $\mathbf{R}=\{\mathbf{r}_p\}_{p=1}^{P}$. Rather than assuming direct prototype correspondence, we characterize their internal relationships following Gromov--Wasserstein metric-structure comparison \cite{memoli2011gw,peyre2016gw}. After independently normalizing each prototype to unit Euclidean norm, we compute squared pairwise distances:
\begin{equation}
\begin{aligned}
\mathbf{C}_{i}[p,q]
&=\left\|
\operatorname{norm}(\mathbf{z}_{ip})
-\operatorname{norm}(\mathbf{z}_{iq})
\right\|_2^2,\\
\mathbf{C}_{R}[p,q]
&=\left\|
\operatorname{norm}(\mathbf{r}_{p})
-\operatorname{norm}(\mathbf{r}_{q})
\right\|_2^2.
\end{aligned}
\end{equation}
Here, $\mathbf{C}_{i}$ describes patient-specific morphological relationships, while $\mathbf{C}_{R}$ captures shared population-level geometry. Both prototype sets contain $P$ vectors with uniform masses assigned by the subsequent GW solver, enabling transport based on within-set geometric compatibility rather than fixed prototype-index correspondence.

\subsection{Gromov--Wasserstein Stochastic Transport}

GW relational transport captures the intrinsic geometry
of patient-specific and population-level prototypes but
does not explicitly account for feature-level proximity.
We therefore develop Gromov--Wasserstein Stochastic
Transport (GWST), which integrates relational coupling
with feature-based entropic OT to construct geometry-aware
endpoints for Schr\"odinger-Bridge-based transport.

For each patient, we compute the squared Euclidean
distance matrix $D_i$ between normalized patient-specific
and reference prototypes, and solve an entropic OT
problem with uniform marginals:
\begin{equation}
\begin{aligned}
\Pi_i^{\mathrm{entropic}}
=\arg\min_{\Pi\in\mathcal{U}(a,b)}
\Bigg[
&\langle D_i,\Pi\rangle\\
&+\varepsilon\sum_{p,r}
\Pi_{pr}(\log\Pi_{pr}-1)
\Bigg],
\end{aligned}
\label{eq:entropic_ot}
\end{equation}
where $a=b=\frac{1}{P}\mathbf{1}$ and $\varepsilon$
controls entropic regularization. The cost matrix is
detached, and the coupling is computed using a
log-domain Sinkhorn algorithm.

The entropic transport component admits an equivalent
static Schr\"odinger formulation. Let $K_i$ denote a
normalized reference coupling with entries
$K_i[p,r]\propto\exp(-D_i[p,r]/\varepsilon)$.
Equation~\eqref{eq:entropic_ot} is then equivalent to
\begin{equation}
\Pi_i^{\mathrm{entropic}}
=
\arg\min_{\Pi\in\mathcal{U}(a,b)}
D_{\mathrm{KL}}(\Pi\|K_i).
\label{eq:static_sb}
\end{equation}
This establishes an entropy-regularized Schr\"odinger
coupling between patient-specific morphological
prototypes and the shared population reference.

To incorporate intrinsic relational geometry, we
combine the entropic and GW couplings through a
convex mixture:
\begin{equation}
\Pi_i^{\mathrm{guided}}
=
(1-\alpha)\Pi_i^{\mathrm{entropic}}
+
\alpha\,\operatorname{stopgrad}
\left(\Pi_i^{\mathrm{GW}}\right),
\label{eq:guided_transport}
\end{equation}
where $\alpha\in[0,1]$ controls the GW contribution.
Both plans satisfy the same marginal constraints,
which are preserved by their convex combination.
The resulting coupling integrates the Schr\"odinger
transport component with GW relational correspondences,
providing geometry-aware endpoints for GeoSFM.

\subsection{Geometric Schr\"odinger Flow Matching and
Survival Prediction}

GWST establishes geometry-aware Schr\"odinger transport
correspondences but does not model their continuous
transformation. We introduce Geometric Schr\"odinger
Flow Matching (GeoSFM), which learns patient-conditioned
continuous dynamics connecting noise-perturbed patient
representations to coupling-weighted reference states.

Given the patient-level representation $h_i$, the
source and target states are defined as
\begin{equation}
\begin{aligned}
X_{i,0} &= \mathbf{1}_P h_i^\top+\epsilon_i,\\
Y_i &= \Pi_i^{\mathrm{guided}}R,\\
\epsilon_i &\sim\mathcal{N}(0,\sigma^2 I),
\end{aligned}
\label{eq:flow_endpoints}
\end{equation}
where Gaussian noise is independently sampled at
each prototype position, and coupling masses are
preserved without row-wise normalization.

The stochastic initialization and GWST-derived
coupling jointly define patient-conditioned endpoint
pairs. The entropic component provides the
Schr\"odinger coupling, while the GW component
incorporates intrinsic morphological geometry into
the transported reference states.

Following conditional optimal-transport flow
matching, we sample $t\sim\mathcal{U}(0,1)$
and construct the interpolated state and target
velocity:
\begin{equation}
\begin{aligned}
X_{i,t} &= (1-t)X_{i,0}+tY_i,\\
U_{i,t} &= Y_i-X_{i,0}.
\end{aligned}
\label{eq:flow_interpolation}
\end{equation}
These conditional paths connect stochastic patient
states with geometry-aware reference endpoints,
providing continuous transport supervision under
the GWST coupling.

The conditional velocity network $v_\theta$ takes
$(X_{i,t},t,h_i)$ as input. The patient condition
is projected and broadcast across prototype
positions before concatenation with state and
time features. The network predicts the target
velocity by minimizing
\begin{equation}
\mathcal{L}_{\mathrm{GeoSFM}}
=
\mathbb{E}_{i,t,\epsilon_i}
\left[
\left\|
v_\theta(X_{i,t},t,h_i)-U_{i,t}
\right\|_2^2
\right].
\label{eq:geosfm_loss}
\end{equation}
This objective learns a continuous flow that
transfers patient-specific morphology toward the
shared population reference.

At inference, the flow is initialized with a
fresh Gaussian perturbation and integrated over
$[0,1]$ using $K$ explicit Euler steps. The
resulting prototype states are mean-pooled and
projected to obtain $h_i^{\mathrm{GeoSFM}}$.

Finally, the original patient representation,
GW-enriched representation, and GeoSFM-derived
representation are concatenated and fused for
survival prediction:
\begin{equation}
\begin{aligned}
H_i &= \operatorname{Fusion}
\left(
[h_i;h_i^{\mathrm{GW}};h_i^{\mathrm{GeoSFM}}]
\right),\\
r_i &= \operatorname{CoxHead}(H_i),
\end{aligned}
\label{eq:survival_prediction}
\end{equation}
where $h_i^{\mathrm{GW}}$ denotes the
geometry-enriched patient representation.

The overall objective combines Cox survival
supervision with geometric and flow-matching
regularization:
\begin{equation}
\begin{aligned}
\mathcal{L}_{\mathrm{total}}
=&\ \mathcal{L}_{\mathrm{Cox}}
+\lambda_{\mathrm{geom}}\mathcal{L}_{\mathrm{geom}}\\
&+\lambda_{\mathrm{FM}}\mathcal{L}_{\mathrm{GeoSFM}},
\end{aligned}
\label{eq:total_loss}
\end{equation}
where Efron's method handles tied event times
in the Cox partial likelihood.

\section{Experiments and Results}
\label{sec:results}

\subsection{Datasets and Implementation Details}

\paragraph{Datasets}

We evaluate GlowSurv on five TCGA cohorts (HNSC, KIRC, LIHC, LUAD, and STAD) with patient-wise training/validation/test splits of 3:1:1, and three CPTAC cohorts (HNSCC, CCRCC, and LUAD) for external evaluation. For CPTAC evaluation, models trained on the corresponding TCGA cohorts are directly applied without further fine-tuning. TCGA includes overall survival (OS), progression-free survival (PFS), and disease-free survival (DFS), while CPTAC includes OS and PFS \cite{liu2018integrated,huang2021cptac_hnscc,clark2019cptac_ccrcc,gillette2020cptac_luad}. CPTAC WSIs are obtained from The Cancer Imaging Archive (TCIA) \cite{cptac_hnscc_tcia2018,cptac_ccrcc_tcia2018,cptac_luad_tcia2018}. Survival times are standardized to months, converting CPTAC days using 365.25/12 days per month. Eligible patients require survival time $>0$, an event indicator, and matched H\&E features.

\paragraph{Implementation}

GlowSurv and other models used UNI2-h-extracted HuggingFace patch features. PPGC employed 256 hidden dimensions, 16 patient-specific and shared reference prototypes, and 0.25 dropout. GWST used 80 GW iterations and log-domain Sinkhorn OT ($\varepsilon=0.05$, 100 iterations), both with uniform marginals. The mixture coefficient $\alpha$ was warmed up linearly to 0.05 over five epochs. GeoSFM employed a 256-dimensional velocity network and $K=3$ Euler steps. Three branch representations were fused into 256 dimensions for Cox prediction. AdamW optimization used a learning rate of $2\times10^{-4}$, weight decay $10^{-5}$, $\lambda_{\mathrm{geom}}=\lambda_{\mathrm{FM}}=0.1$, batch size 4, and up to 100 epochs. Gradient clipping was set to 1.0, with early stopping patience of 15 epochs. Checkpoints were selected by validation C-index. See Appendix Sec.~\ref{sm_experiments}.

\begin{table*}[t]
\centering
\caption{Results of prognosis prediction on five TCGA datasets with three outcomes.}
\label{tab:glowsurv_comparison}
\setlength{\tabcolsep}{3.5pt}
\renewcommand{\arraystretch}{1.12}
\resizebox{\textwidth}{!}{%
\begin{tabular}{c|c|ccc|ccc|ccc}
\hline\hline
\multirow{2}{*}{Dataset} & \multirow{2}{*}{Method} & \multicolumn{3}{c|}{OS} & \multicolumn{3}{c|}{PFS} & \multicolumn{3}{c}{DFS} \\
\cline{3-11}
 & & C-index & AUROC (1 year) & AUROC (2 years) & C-index & AUROC (1 year) & AUROC (2 years) & C-index & AUROC (1 year) & AUROC (2 years) \\
\hline\hline
 \multirow{10}{*}{\rotatebox{90}{TCGA-HNSC}} & MaxMIL & {\large $0.555_{\scriptscriptstyle\pm 0.039}$} & {\large $0.586_{\scriptscriptstyle\pm 0.104}$} & {\large $0.561_{\scriptscriptstyle\pm 0.030}$} & {\large $0.545_{\scriptscriptstyle\pm 0.005}$} & {\large $0.527_{\scriptscriptstyle\pm 0.038}$} & {\large $0.572_{\scriptscriptstyle\pm 0.031}$} & {\large $0.512_{\scriptscriptstyle\pm 0.059}$} & {\large $0.497_{\scriptscriptstyle\pm 0.067}$} & {\large $0.572_{\scriptscriptstyle\pm 0.057}$} \\
  & ABMIL & {\large $0.598_{\scriptscriptstyle\pm 0.027}$} & {\large $0.611_{\scriptscriptstyle\pm 0.034}$} & {\large $0.633_{\scriptscriptstyle\pm 0.077}$} & {\large $0.590_{\scriptscriptstyle\pm 0.021}$} & \underline{{\large $0.614_{\scriptscriptstyle\pm 0.027}$}} & {\large $0.635_{\scriptscriptstyle\pm 0.014}$} & {\large $0.631_{\scriptscriptstyle\pm 0.031}$} & {\large $0.661_{\scriptscriptstyle\pm 0.032}$} & {\large $0.677_{\scriptscriptstyle\pm 0.020}$} \\
  & TransMIL & {\large $0.609_{\scriptscriptstyle\pm 0.039}$} & \underline{{\large $0.625_{\scriptscriptstyle\pm 0.107}$}} & {\large $0.631_{\scriptscriptstyle\pm 0.049}$} & \underline{{\large $0.591_{\scriptscriptstyle\pm 0.034}$}} & {\large $0.603_{\scriptscriptstyle\pm 0.048}$} & {\large $0.617_{\scriptscriptstyle\pm 0.040}$} & \underline{{\large $0.635_{\scriptscriptstyle\pm 0.007}$}} & {\large $\boldsymbol{0.696_{\scriptscriptstyle\pm 0.019}}$} & {\large $0.674_{\scriptscriptstyle\pm 0.032}$} \\
  & DSMIL & {\large $0.550_{\scriptscriptstyle\pm 0.007}$} & {\large $0.584_{\scriptscriptstyle\pm 0.039}$} & {\large $0.548_{\scriptscriptstyle\pm 0.022}$} & {\large $0.569_{\scriptscriptstyle\pm 0.037}$} & {\large $0.573_{\scriptscriptstyle\pm 0.032}$} & {\large $0.594_{\scriptscriptstyle\pm 0.030}$} & {\large $0.587_{\scriptscriptstyle\pm 0.030}$} & {\large $0.631_{\scriptscriptstyle\pm 0.042}$} & {\large $0.596_{\scriptscriptstyle\pm 0.008}$} \\
  & CLAM & \underline{{\large $0.618_{\scriptscriptstyle\pm 0.030}$}} & {\large $0.624_{\scriptscriptstyle\pm 0.104}$} & \underline{{\large $0.661_{\scriptscriptstyle\pm 0.051}$}} & {\large $0.590_{\scriptscriptstyle\pm 0.036}$} & {\large $0.600_{\scriptscriptstyle\pm 0.073}$} & \underline{{\large $0.652_{\scriptscriptstyle\pm 0.027}$}} & {\large $\boldsymbol{0.641_{\scriptscriptstyle\pm 0.009}}$} & \underline{{\large $0.694_{\scriptscriptstyle\pm 0.037}$}} & {\large $\boldsymbol{0.692_{\scriptscriptstyle\pm 0.031}}$} \\
  & MICO-MIL & {\large $0.596_{\scriptscriptstyle\pm 0.043}$} & {\large $0.552_{\scriptscriptstyle\pm 0.057}$} & {\large $0.645_{\scriptscriptstyle\pm 0.098}$} & {\large $0.580_{\scriptscriptstyle\pm 0.036}$} & {\large $0.600_{\scriptscriptstyle\pm 0.039}$} & {\large $0.611_{\scriptscriptstyle\pm 0.027}$} & {\large $0.634_{\scriptscriptstyle\pm 0.005}$} & {\large $0.683_{\scriptscriptstyle\pm 0.039}$} & \underline{{\large $0.684_{\scriptscriptstyle\pm 0.019}$}} \\
  & CDP-MIL & {\large $0.505_{\scriptscriptstyle\pm 0.040}$} & {\large $0.541_{\scriptscriptstyle\pm 0.050}$} & {\large $0.474_{\scriptscriptstyle\pm 0.061}$} & {\large $0.499_{\scriptscriptstyle\pm 0.031}$} & {\large $0.483_{\scriptscriptstyle\pm 0.044}$} & {\large $0.478_{\scriptscriptstyle\pm 0.069}$} & {\large $0.489_{\scriptscriptstyle\pm 0.090}$} & {\large $0.464_{\scriptscriptstyle\pm 0.119}$} & {\large $0.458_{\scriptscriptstyle\pm 0.109}$} \\
  & OTSurv & {\large $0.590_{\scriptscriptstyle\pm 0.051}$} & {\large $0.598_{\scriptscriptstyle\pm 0.102}$} & {\large $0.606_{\scriptscriptstyle\pm 0.092}$} & {\large $0.565_{\scriptscriptstyle\pm 0.050}$} & {\large $0.565_{\scriptscriptstyle\pm 0.074}$} & {\large $0.593_{\scriptscriptstyle\pm 0.059}$} & {\large $0.615_{\scriptscriptstyle\pm 0.020}$} & {\large $0.668_{\scriptscriptstyle\pm 0.019}$} & {\large $0.662_{\scriptscriptstyle\pm 0.025}$} \\
  & MMP-OT & {\large $0.602_{\scriptscriptstyle\pm 0.041}$} & {\large $0.618_{\scriptscriptstyle\pm 0.137}$} & {\large $0.616_{\scriptscriptstyle\pm 0.056}$} & {\large $0.578_{\scriptscriptstyle\pm 0.027}$} & {\large $0.598_{\scriptscriptstyle\pm 0.042}$} & {\large $0.607_{\scriptscriptstyle\pm 0.036}$} & {\large $0.617_{\scriptscriptstyle\pm 0.011}$} & {\large $0.658_{\scriptscriptstyle\pm 0.040}$} & {\large $0.659_{\scriptscriptstyle\pm 0.027}$} \\
  & GlowSurv (Ours) & {\large $\boldsymbol{0.640_{\scriptscriptstyle\pm 0.018}}$} & {\large $\boldsymbol{0.651_{\scriptscriptstyle\pm 0.099}}$} & {\large $\boldsymbol{0.670_{\scriptscriptstyle\pm 0.045}}$} & {\large $\boldsymbol{0.627_{\scriptscriptstyle\pm 0.007}}$} & {\large $\boldsymbol{0.648_{\scriptscriptstyle\pm 0.009}}$} & {\large $\boldsymbol{0.660_{\scriptscriptstyle\pm 0.029}}$} & {\large $0.629_{\scriptscriptstyle\pm 0.024}$} & {\large $0.671_{\scriptscriptstyle\pm 0.054}$} & {\large $0.630_{\scriptscriptstyle\pm 0.028}$} \\
\hline
 \multirow{10}{*}{\rotatebox{90}{TCGA-KIRC}} & MaxMIL & {\large $0.598_{\scriptscriptstyle\pm 0.019}$} & {\large $0.648_{\scriptscriptstyle\pm 0.068}$} & {\large $0.640_{\scriptscriptstyle\pm 0.031}$} & {\large $0.623_{\scriptscriptstyle\pm 0.013}$} & {\large $0.655_{\scriptscriptstyle\pm 0.009}$} & {\large $0.679_{\scriptscriptstyle\pm 0.038}$} & {\large $0.622_{\scriptscriptstyle\pm 0.008}$} & {\large $0.605_{\scriptscriptstyle\pm 0.095}$} & {\large $0.658_{\scriptscriptstyle\pm 0.024}$} \\
  & ABMIL & \underline{{\large $0.724_{\scriptscriptstyle\pm 0.016}$}} & {\large $0.820_{\scriptscriptstyle\pm 0.067}$} & \underline{{\large $0.742_{\scriptscriptstyle\pm 0.069}$}} & {\large $0.723_{\scriptscriptstyle\pm 0.041}$} & {\large $0.772_{\scriptscriptstyle\pm 0.044}$} & {\large $0.760_{\scriptscriptstyle\pm 0.070}$} & {\large $0.746_{\scriptscriptstyle\pm 0.027}$} & {\large $0.747_{\scriptscriptstyle\pm 0.081}$} & {\large $0.801_{\scriptscriptstyle\pm 0.045}$} \\
  & TransMIL & {\large $0.699_{\scriptscriptstyle\pm 0.006}$} & {\large $0.806_{\scriptscriptstyle\pm 0.054}$} & {\large $0.720_{\scriptscriptstyle\pm 0.067}$} & {\large $0.706_{\scriptscriptstyle\pm 0.054}$} & {\large $0.756_{\scriptscriptstyle\pm 0.083}$} & {\large $0.723_{\scriptscriptstyle\pm 0.069}$} & {\large $0.725_{\scriptscriptstyle\pm 0.030}$} & {\large $0.717_{\scriptscriptstyle\pm 0.121}$} & {\large $0.782_{\scriptscriptstyle\pm 0.047}$} \\
  & DSMIL & {\large $0.660_{\scriptscriptstyle\pm 0.021}$} & {\large $0.645_{\scriptscriptstyle\pm 0.072}$} & {\large $0.634_{\scriptscriptstyle\pm 0.052}$} & {\large $0.687_{\scriptscriptstyle\pm 0.035}$} & {\large $0.746_{\scriptscriptstyle\pm 0.088}$} & {\large $0.722_{\scriptscriptstyle\pm 0.058}$} & {\large $0.687_{\scriptscriptstyle\pm 0.027}$} & {\large $0.737_{\scriptscriptstyle\pm 0.073}$} & {\large $0.733_{\scriptscriptstyle\pm 0.049}$} \\
  & CLAM & {\large $0.713_{\scriptscriptstyle\pm 0.010}$} & \underline{{\large $0.834_{\scriptscriptstyle\pm 0.072}$}} & {\large $0.735_{\scriptscriptstyle\pm 0.056}$} & {\large $0.719_{\scriptscriptstyle\pm 0.039}$} & {\large $0.760_{\scriptscriptstyle\pm 0.054}$} & \underline{{\large $0.764_{\scriptscriptstyle\pm 0.073}$}} & {\large $0.749_{\scriptscriptstyle\pm 0.023}$} & \underline{{\large $0.779_{\scriptscriptstyle\pm 0.042}$}} & {\large $0.790_{\scriptscriptstyle\pm 0.043}$} \\
  & MICO-MIL & {\large $0.713_{\scriptscriptstyle\pm 0.023}$} & {\large $0.758_{\scriptscriptstyle\pm 0.114}$} & {\large $0.736_{\scriptscriptstyle\pm 0.062}$} & \underline{{\large $0.728_{\scriptscriptstyle\pm 0.022}$}} & \underline{{\large $0.792_{\scriptscriptstyle\pm 0.033}$}} & {\large $0.763_{\scriptscriptstyle\pm 0.047}$} & \underline{{\large $0.753_{\scriptscriptstyle\pm 0.006}$}} & {\large $0.776_{\scriptscriptstyle\pm 0.074}$} & \underline{{\large $0.809_{\scriptscriptstyle\pm 0.032}$}} \\
  & CDP-MIL & {\large $0.574_{\scriptscriptstyle\pm 0.044}$} & {\large $0.590_{\scriptscriptstyle\pm 0.184}$} & {\large $0.580_{\scriptscriptstyle\pm 0.028}$} & {\large $0.573_{\scriptscriptstyle\pm 0.028}$} & {\large $0.595_{\scriptscriptstyle\pm 0.036}$} & {\large $0.612_{\scriptscriptstyle\pm 0.008}$} & {\large $0.596_{\scriptscriptstyle\pm 0.060}$} & {\large $0.564_{\scriptscriptstyle\pm 0.070}$} & {\large $0.648_{\scriptscriptstyle\pm 0.043}$} \\
  & OTSurv & {\large $0.687_{\scriptscriptstyle\pm 0.031}$} & {\large $0.789_{\scriptscriptstyle\pm 0.075}$} & {\large $0.716_{\scriptscriptstyle\pm 0.104}$} & {\large $0.700_{\scriptscriptstyle\pm 0.044}$} & {\large $0.735_{\scriptscriptstyle\pm 0.056}$} & {\large $0.729_{\scriptscriptstyle\pm 0.083}$} & {\large $0.723_{\scriptscriptstyle\pm 0.012}$} & {\large $0.735_{\scriptscriptstyle\pm 0.093}$} & {\large $0.755_{\scriptscriptstyle\pm 0.030}$} \\
  & MMP-OT & {\large $0.696_{\scriptscriptstyle\pm 0.027}$} & {\large $0.770_{\scriptscriptstyle\pm 0.084}$} & {\large $0.733_{\scriptscriptstyle\pm 0.050}$} & {\large $0.697_{\scriptscriptstyle\pm 0.050}$} & {\large $0.741_{\scriptscriptstyle\pm 0.057}$} & {\large $0.704_{\scriptscriptstyle\pm 0.090}$} & {\large $0.747_{\scriptscriptstyle\pm 0.014}$} & {\large $0.721_{\scriptscriptstyle\pm 0.035}$} & {\large $0.786_{\scriptscriptstyle\pm 0.031}$} \\
  & GlowSurv (Ours) & {\large $\boldsymbol{0.759_{\scriptscriptstyle\pm 0.027}}$} & {\large $\boldsymbol{0.842_{\scriptscriptstyle\pm 0.023}}$} & {\large $\boldsymbol{0.790_{\scriptscriptstyle\pm 0.048}}$} & {\large $\boldsymbol{0.766_{\scriptscriptstyle\pm 0.010}}$} & {\large $\boldsymbol{0.811_{\scriptscriptstyle\pm 0.064}}$} & {\large $\boldsymbol{0.824_{\scriptscriptstyle\pm 0.018}}$} & {\large $\boldsymbol{0.797_{\scriptscriptstyle\pm 0.040}}$} & {\large $\boldsymbol{0.835_{\scriptscriptstyle\pm 0.089}}$} & {\large $\boldsymbol{0.849_{\scriptscriptstyle\pm 0.040}}$} \\
\hline
 \multirow{10}{*}{\rotatebox{90}{TCGA-LIHC}} & MaxMIL & {\large $0.636_{\scriptscriptstyle\pm 0.019}$} & {\large $0.677_{\scriptscriptstyle\pm 0.048}$} & {\large $0.707_{\scriptscriptstyle\pm 0.044}$} & {\large $0.556_{\scriptscriptstyle\pm 0.044}$} & {\large $0.593_{\scriptscriptstyle\pm 0.058}$} & \underline{{\large $0.656_{\scriptscriptstyle\pm 0.040}$}} & {\large $0.556_{\scriptscriptstyle\pm 0.017}$} & {\large $0.604_{\scriptscriptstyle\pm 0.057}$} & \underline{{\large $0.664_{\scriptscriptstyle\pm 0.089}$}} \\
  & ABMIL & {\large $0.695_{\scriptscriptstyle\pm 0.028}$} & {\large $0.757_{\scriptscriptstyle\pm 0.016}$} & {\large $0.759_{\scriptscriptstyle\pm 0.074}$} & {\large $0.582_{\scriptscriptstyle\pm 0.054}$} & {\large $0.620_{\scriptscriptstyle\pm 0.080}$} & {\large $0.632_{\scriptscriptstyle\pm 0.057}$} & \underline{{\large $0.600_{\scriptscriptstyle\pm 0.015}$}} & \underline{{\large $0.666_{\scriptscriptstyle\pm 0.044}$}} & {\large $0.658_{\scriptscriptstyle\pm 0.080}$} \\
  & TransMIL & {\large $0.691_{\scriptscriptstyle\pm 0.030}$} & {\large $0.751_{\scriptscriptstyle\pm 0.041}$} & {\large $0.761_{\scriptscriptstyle\pm 0.013}$} & {\large $0.607_{\scriptscriptstyle\pm 0.010}$} & {\large $0.683_{\scriptscriptstyle\pm 0.060}$} & {\large $0.635_{\scriptscriptstyle\pm 0.079}$} & {\large $0.561_{\scriptscriptstyle\pm 0.050}$} & {\large $0.612_{\scriptscriptstyle\pm 0.073}$} & {\large $0.575_{\scriptscriptstyle\pm 0.033}$} \\
  & DSMIL & {\large $0.673_{\scriptscriptstyle\pm 0.014}$} & {\large $0.706_{\scriptscriptstyle\pm 0.027}$} & {\large $0.728_{\scriptscriptstyle\pm 0.042}$} & {\large $0.576_{\scriptscriptstyle\pm 0.022}$} & {\large $0.637_{\scriptscriptstyle\pm 0.043}$} & {\large $0.601_{\scriptscriptstyle\pm 0.080}$} & {\large $0.577_{\scriptscriptstyle\pm 0.029}$} & {\large $0.657_{\scriptscriptstyle\pm 0.044}$} & {\large $0.597_{\scriptscriptstyle\pm 0.049}$} \\
  & CLAM & {\large $0.708_{\scriptscriptstyle\pm 0.016}$} & {\large $0.764_{\scriptscriptstyle\pm 0.003}$} & {\large $0.754_{\scriptscriptstyle\pm 0.026}$} & {\large $0.607_{\scriptscriptstyle\pm 0.053}$} & {\large $0.677_{\scriptscriptstyle\pm 0.074}$} & {\large $0.637_{\scriptscriptstyle\pm 0.104}$} & {\large $0.573_{\scriptscriptstyle\pm 0.062}$} & {\large $0.623_{\scriptscriptstyle\pm 0.074}$} & {\large $0.604_{\scriptscriptstyle\pm 0.013}$} \\
  & MICO-MIL & {\large $0.698_{\scriptscriptstyle\pm 0.042}$} & {\large $0.722_{\scriptscriptstyle\pm 0.017}$} & {\large $0.741_{\scriptscriptstyle\pm 0.032}$} & \underline{{\large $0.616_{\scriptscriptstyle\pm 0.063}$}} & \underline{{\large $0.686_{\scriptscriptstyle\pm 0.082}$}} & {\large $0.649_{\scriptscriptstyle\pm 0.085}$} & {\large $0.569_{\scriptscriptstyle\pm 0.062}$} & {\large $0.618_{\scriptscriptstyle\pm 0.082}$} & {\large $0.560_{\scriptscriptstyle\pm 0.041}$} \\
  & CDP-MIL & {\large $0.584_{\scriptscriptstyle\pm 0.030}$} & {\large $0.639_{\scriptscriptstyle\pm 0.126}$} & {\large $0.591_{\scriptscriptstyle\pm 0.043}$} & {\large $0.520_{\scriptscriptstyle\pm 0.043}$} & {\large $0.566_{\scriptscriptstyle\pm 0.057}$} & {\large $0.475_{\scriptscriptstyle\pm 0.091}$} & {\large $0.501_{\scriptscriptstyle\pm 0.066}$} & {\large $0.493_{\scriptscriptstyle\pm 0.079}$} & {\large $0.500_{\scriptscriptstyle\pm 0.096}$} \\
  & OTSurv & \underline{{\large $0.714_{\scriptscriptstyle\pm 0.010}$}} & {\large $0.755_{\scriptscriptstyle\pm 0.014}$} & \underline{{\large $0.770_{\scriptscriptstyle\pm 0.032}$}} & {\large $0.599_{\scriptscriptstyle\pm 0.075}$} & {\large $0.646_{\scriptscriptstyle\pm 0.111}$} & {\large $0.621_{\scriptscriptstyle\pm 0.150}$} & {\large $0.565_{\scriptscriptstyle\pm 0.056}$} & {\large $0.636_{\scriptscriptstyle\pm 0.059}$} & {\large $0.648_{\scriptscriptstyle\pm 0.148}$} \\
  & MMP-OT & {\large $0.707_{\scriptscriptstyle\pm 0.035}$} & \underline{{\large $0.774_{\scriptscriptstyle\pm 0.046}$}} & {\large $0.756_{\scriptscriptstyle\pm 0.021}$} & {\large $0.568_{\scriptscriptstyle\pm 0.056}$} & {\large $0.609_{\scriptscriptstyle\pm 0.083}$} & {\large $0.550_{\scriptscriptstyle\pm 0.168}$} & {\large $0.588_{\scriptscriptstyle\pm 0.030}$} & {\large $0.664_{\scriptscriptstyle\pm 0.018}$} & {\large $0.585_{\scriptscriptstyle\pm 0.025}$} \\
  & GlowSurv (Ours) & {\large $\boldsymbol{0.759_{\scriptscriptstyle\pm 0.011}}$} & {\large $\boldsymbol{0.830_{\scriptscriptstyle\pm 0.045}}$} & {\large $\boldsymbol{0.785_{\scriptscriptstyle\pm 0.050}}$} & {\large $\boldsymbol{0.668_{\scriptscriptstyle\pm 0.019}}$} & {\large $\boldsymbol{0.751_{\scriptscriptstyle\pm 0.027}}$} & {\large $\boldsymbol{0.736_{\scriptscriptstyle\pm 0.056}}$} & {\large $\boldsymbol{0.660_{\scriptscriptstyle\pm 0.059}}$} & {\large $\boldsymbol{0.717_{\scriptscriptstyle\pm 0.062}}$} & {\large $\boldsymbol{0.687_{\scriptscriptstyle\pm 0.048}}$} \\
\hline
 \multirow{10}{*}{\rotatebox{90}{TCGA-LUAD}} & MaxMIL & {\large $0.517_{\scriptscriptstyle\pm 0.032}$} & {\large $0.523_{\scriptscriptstyle\pm 0.087}$} & {\large $0.552_{\scriptscriptstyle\pm 0.061}$} & {\large $0.539_{\scriptscriptstyle\pm 0.050}$} & {\large $0.570_{\scriptscriptstyle\pm 0.096}$} & {\large $0.507_{\scriptscriptstyle\pm 0.073}$} & {\large $0.552_{\scriptscriptstyle\pm 0.021}$} & {\large $0.572_{\scriptscriptstyle\pm 0.014}$} & {\large $0.537_{\scriptscriptstyle\pm 0.021}$} \\
  & ABMIL & {\large $0.608_{\scriptscriptstyle\pm 0.014}$} & {\large $0.655_{\scriptscriptstyle\pm 0.007}$} & {\large $0.598_{\scriptscriptstyle\pm 0.028}$} & {\large $0.595_{\scriptscriptstyle\pm 0.008}$} & {\large $0.669_{\scriptscriptstyle\pm 0.069}$} & {\large $0.569_{\scriptscriptstyle\pm 0.035}$} & {\large $0.620_{\scriptscriptstyle\pm 0.032}$} & {\large $0.667_{\scriptscriptstyle\pm 0.059}$} & {\large $0.623_{\scriptscriptstyle\pm 0.055}$} \\
  & TransMIL & \underline{{\large $0.639_{\scriptscriptstyle\pm 0.006}$}} & {\large $\boldsymbol{0.715_{\scriptscriptstyle\pm 0.014}}$} & {\large $\boldsymbol{0.629_{\scriptscriptstyle\pm 0.071}}$} & {\large $0.586_{\scriptscriptstyle\pm 0.023}$} & {\large $0.605_{\scriptscriptstyle\pm 0.093}$} & {\large $0.580_{\scriptscriptstyle\pm 0.058}$} & \underline{{\large $0.633_{\scriptscriptstyle\pm 0.003}$}} & \underline{{\large $0.689_{\scriptscriptstyle\pm 0.051}$}} & \underline{{\large $0.654_{\scriptscriptstyle\pm 0.062}$}} \\
  & DSMIL & {\large $0.604_{\scriptscriptstyle\pm 0.015}$} & {\large $0.668_{\scriptscriptstyle\pm 0.013}$} & {\large $0.566_{\scriptscriptstyle\pm 0.017}$} & {\large $0.587_{\scriptscriptstyle\pm 0.025}$} & {\large $0.636_{\scriptscriptstyle\pm 0.070}$} & {\large $0.539_{\scriptscriptstyle\pm 0.018}$} & {\large $0.577_{\scriptscriptstyle\pm 0.028}$} & {\large $0.630_{\scriptscriptstyle\pm 0.055}$} & {\large $0.572_{\scriptscriptstyle\pm 0.086}$} \\
  & CLAM & {\large $0.619_{\scriptscriptstyle\pm 0.025}$} & {\large $0.699_{\scriptscriptstyle\pm 0.074}$} & {\large $0.604_{\scriptscriptstyle\pm 0.071}$} & \underline{{\large $0.606_{\scriptscriptstyle\pm 0.012}$}} & \underline{{\large $0.678_{\scriptscriptstyle\pm 0.023}$}} & {\large $0.555_{\scriptscriptstyle\pm 0.027}$} & {\large $0.614_{\scriptscriptstyle\pm 0.015}$} & {\large $0.675_{\scriptscriptstyle\pm 0.087}$} & {\large $0.621_{\scriptscriptstyle\pm 0.038}$} \\
  & MICO-MIL & {\large $0.609_{\scriptscriptstyle\pm 0.023}$} & {\large $0.687_{\scriptscriptstyle\pm 0.027}$} & {\large $0.588_{\scriptscriptstyle\pm 0.081}$} & {\large $0.603_{\scriptscriptstyle\pm 0.013}$} & {\large $0.671_{\scriptscriptstyle\pm 0.066}$} & \underline{{\large $0.611_{\scriptscriptstyle\pm 0.064}$}} & {\large $0.588_{\scriptscriptstyle\pm 0.018}$} & {\large $0.626_{\scriptscriptstyle\pm 0.116}$} & {\large $0.577_{\scriptscriptstyle\pm 0.033}$} \\
  & CDP-MIL & {\large $0.540_{\scriptscriptstyle\pm 0.028}$} & {\large $0.530_{\scriptscriptstyle\pm 0.029}$} & {\large $0.537_{\scriptscriptstyle\pm 0.062}$} & {\large $0.562_{\scriptscriptstyle\pm 0.017}$} & {\large $0.605_{\scriptscriptstyle\pm 0.041}$} & {\large $0.524_{\scriptscriptstyle\pm 0.033}$} & {\large $0.547_{\scriptscriptstyle\pm 0.041}$} & {\large $0.651_{\scriptscriptstyle\pm 0.122}$} & {\large $0.518_{\scriptscriptstyle\pm 0.088}$} \\
  & OTSurv & {\large $0.597_{\scriptscriptstyle\pm 0.026}$} & {\large $0.684_{\scriptscriptstyle\pm 0.016}$} & {\large $0.551_{\scriptscriptstyle\pm 0.063}$} & {\large $0.589_{\scriptscriptstyle\pm 0.018}$} & {\large $0.628_{\scriptscriptstyle\pm 0.077}$} & {\large $0.542_{\scriptscriptstyle\pm 0.044}$} & {\large $0.589_{\scriptscriptstyle\pm 0.034}$} & {\large $0.642_{\scriptscriptstyle\pm 0.097}$} & {\large $0.585_{\scriptscriptstyle\pm 0.028}$} \\
  & MMP-OT & {\large $0.605_{\scriptscriptstyle\pm 0.016}$} & {\large $0.598_{\scriptscriptstyle\pm 0.052}$} & {\large $0.597_{\scriptscriptstyle\pm 0.030}$} & \underline{{\large $0.606_{\scriptscriptstyle\pm 0.012}$}} & {\large $0.649_{\scriptscriptstyle\pm 0.110}$} & {\large $0.600_{\scriptscriptstyle\pm 0.043}$} & {\large $0.611_{\scriptscriptstyle\pm 0.031}$} & {\large $0.674_{\scriptscriptstyle\pm 0.037}$} & {\large $0.611_{\scriptscriptstyle\pm 0.026}$} \\
  & GlowSurv (Ours) & {\large $\boldsymbol{0.649_{\scriptscriptstyle\pm 0.025}}$} & \underline{{\large $0.702_{\scriptscriptstyle\pm 0.024}$}} & \underline{{\large $0.615_{\scriptscriptstyle\pm 0.072}$}} & {\large $\boldsymbol{0.631_{\scriptscriptstyle\pm 0.017}}$} & {\large $\boldsymbol{0.686_{\scriptscriptstyle\pm 0.025}}$} & {\large $\boldsymbol{0.613_{\scriptscriptstyle\pm 0.045}}$} & {\large $\boldsymbol{0.677_{\scriptscriptstyle\pm 0.031}}$} & {\large $\boldsymbol{0.727_{\scriptscriptstyle\pm 0.039}}$} & {\large $\boldsymbol{0.688_{\scriptscriptstyle\pm 0.046}}$} \\
\hline
 \multirow{10}{*}{\rotatebox{90}{TCGA-STAD}} & MaxMIL & {\large $0.565_{\scriptscriptstyle\pm 0.027}$} & {\large $0.569_{\scriptscriptstyle\pm 0.071}$} & {\large $0.622_{\scriptscriptstyle\pm 0.072}$} & {\large $0.542_{\scriptscriptstyle\pm 0.018}$} & {\large $0.514_{\scriptscriptstyle\pm 0.025}$} & {\large $0.642_{\scriptscriptstyle\pm 0.022}$} & {\large $0.576_{\scriptscriptstyle\pm 0.007}$} & {\large $0.573_{\scriptscriptstyle\pm 0.065}$} & {\large $0.631_{\scriptscriptstyle\pm 0.063}$} \\
  & ABMIL & {\large $0.574_{\scriptscriptstyle\pm 0.022}$} & {\large $0.568_{\scriptscriptstyle\pm 0.035}$} & {\large $0.638_{\scriptscriptstyle\pm 0.064}$} & {\large $0.585_{\scriptscriptstyle\pm 0.029}$} & {\large $0.600_{\scriptscriptstyle\pm 0.024}$} & {\large $\boldsymbol{0.704_{\scriptscriptstyle\pm 0.052}}$} & {\large $0.605_{\scriptscriptstyle\pm 0.098}$} & {\large $0.587_{\scriptscriptstyle\pm 0.093}$} & {\large $0.697_{\scriptscriptstyle\pm 0.166}$} \\
  & TransMIL & {\large $0.601_{\scriptscriptstyle\pm 0.038}$} & {\large $0.607_{\scriptscriptstyle\pm 0.056}$} & \underline{{\large $0.653_{\scriptscriptstyle\pm 0.112}$}} & \underline{{\large $0.608_{\scriptscriptstyle\pm 0.005}$}} & {\large $\boldsymbol{0.623_{\scriptscriptstyle\pm 0.037}}$} & \underline{{\large $0.677_{\scriptscriptstyle\pm 0.015}$}} & \underline{{\large $0.664_{\scriptscriptstyle\pm 0.052}$}} & \underline{{\large $0.632_{\scriptscriptstyle\pm 0.056}$}} & {\large $0.704_{\scriptscriptstyle\pm 0.063}$} \\
  & DSMIL & {\large $0.579_{\scriptscriptstyle\pm 0.008}$} & {\large $0.586_{\scriptscriptstyle\pm 0.033}$} & {\large $0.616_{\scriptscriptstyle\pm 0.017}$} & {\large $0.550_{\scriptscriptstyle\pm 0.033}$} & {\large $0.545_{\scriptscriptstyle\pm 0.080}$} & {\large $0.625_{\scriptscriptstyle\pm 0.018}$} & {\large $0.582_{\scriptscriptstyle\pm 0.052}$} & {\large $0.588_{\scriptscriptstyle\pm 0.129}$} & {\large $0.681_{\scriptscriptstyle\pm 0.091}$} \\
  & CLAM & {\large $0.582_{\scriptscriptstyle\pm 0.028}$} & {\large $0.610_{\scriptscriptstyle\pm 0.028}$} & {\large $0.619_{\scriptscriptstyle\pm 0.084}$} & {\large $0.576_{\scriptscriptstyle\pm 0.010}$} & {\large $0.589_{\scriptscriptstyle\pm 0.022}$} & {\large $0.625_{\scriptscriptstyle\pm 0.032}$} & {\large $0.633_{\scriptscriptstyle\pm 0.051}$} & {\large $0.624_{\scriptscriptstyle\pm 0.084}$} & \underline{{\large $0.725_{\scriptscriptstyle\pm 0.130}$}} \\
  & MICO-MIL & {\large $0.591_{\scriptscriptstyle\pm 0.028}$} & {\large $0.611_{\scriptscriptstyle\pm 0.027}$} & {\large $0.640_{\scriptscriptstyle\pm 0.101}$} & {\large $0.569_{\scriptscriptstyle\pm 0.013}$} & {\large $0.594_{\scriptscriptstyle\pm 0.072}$} & {\large $0.663_{\scriptscriptstyle\pm 0.064}$} & {\large $0.625_{\scriptscriptstyle\pm 0.081}$} & {\large $0.630_{\scriptscriptstyle\pm 0.118}$} & {\large $0.683_{\scriptscriptstyle\pm 0.116}$} \\
  & CDP-MIL & {\large $0.516_{\scriptscriptstyle\pm 0.058}$} & {\large $0.464_{\scriptscriptstyle\pm 0.111}$} & {\large $0.564_{\scriptscriptstyle\pm 0.052}$} & {\large $0.563_{\scriptscriptstyle\pm 0.044}$} & {\large $0.563_{\scriptscriptstyle\pm 0.067}$} & {\large $0.617_{\scriptscriptstyle\pm 0.098}$} & {\large $0.577_{\scriptscriptstyle\pm 0.058}$} & {\large $0.592_{\scriptscriptstyle\pm 0.080}$} & {\large $0.633_{\scriptscriptstyle\pm 0.080}$} \\
  & OTSurv & {\large $0.600_{\scriptscriptstyle\pm 0.030}$} & {\large $0.627_{\scriptscriptstyle\pm 0.037}$} & {\large $0.632_{\scriptscriptstyle\pm 0.051}$} & {\large $0.567_{\scriptscriptstyle\pm 0.013}$} & {\large $0.593_{\scriptscriptstyle\pm 0.057}$} & {\large $0.631_{\scriptscriptstyle\pm 0.045}$} & {\large $0.608_{\scriptscriptstyle\pm 0.106}$} & {\large $0.591_{\scriptscriptstyle\pm 0.151}$} & {\large $0.679_{\scriptscriptstyle\pm 0.152}$} \\
  & MMP-OT & \underline{{\large $0.605_{\scriptscriptstyle\pm 0.018}$}} & \underline{{\large $0.633_{\scriptscriptstyle\pm 0.041}$}} & {\large $0.604_{\scriptscriptstyle\pm 0.082}$} & {\large $0.564_{\scriptscriptstyle\pm 0.010}$} & {\large $0.587_{\scriptscriptstyle\pm 0.041}$} & {\large $0.599_{\scriptscriptstyle\pm 0.024}$} & {\large $0.612_{\scriptscriptstyle\pm 0.079}$} & {\large $0.612_{\scriptscriptstyle\pm 0.091}$} & {\large $0.683_{\scriptscriptstyle\pm 0.118}$} \\
  & GlowSurv (Ours) & {\large $\boldsymbol{0.646_{\scriptscriptstyle\pm 0.025}}$} & {\large $\boldsymbol{0.660_{\scriptscriptstyle\pm 0.089}}$} & {\large $\boldsymbol{0.667_{\scriptscriptstyle\pm 0.068}}$} & {\large $\boldsymbol{0.612_{\scriptscriptstyle\pm 0.023}}$} & \underline{{\large $0.610_{\scriptscriptstyle\pm 0.052}$}} & {\large $0.652_{\scriptscriptstyle\pm 0.084}$} & {\large $\boldsymbol{0.706_{\scriptscriptstyle\pm 0.019}}$} & {\large $\boldsymbol{0.748_{\scriptscriptstyle\pm 0.067}}$} & {\large $\boldsymbol{0.737_{\scriptscriptstyle\pm 0.041}}$} \\
\hline
\hline\hline
\end{tabular}%
}
\end{table*}

\subsection{Comparisons with State-of-the-Art}

\paragraph{Compared Methods}
We compare GlowSurv against nine MIL baselines across four aggregation paradigms: conventional pooling (MaxMIL); feature-based MIL (ABMIL \cite{ilse2018abmil}, TransMIL \cite{shao2021transmil}, and DSMIL \cite{li2021dsmil}); prototype- and cluster-based MIL (CLAM \cite{lu2021clam}, MiCo-MIL \cite{li2025mico}, and cDP-MIL \cite{chen2024cdpmil}); and optimal transport-based MIL (OTSurv \cite{ren2025otsurv} and MMP-OT \cite{song2024mmp}). These methods cover fixed pooling, attention and contextual aggregation, prototype modeling, and transport-based correspondence.

\begin{table*}[t]
\centering
\caption{Ablation study of GlowSurv.}
\label{tab:ablation}
\setlength{\tabcolsep}{3.5pt}
\renewcommand{\arraystretch}{1.35}
\setlength{\extrarowheight}{2pt}
\resizebox{\textwidth}{!}{%
\begin{tabular}{c|c|ccc|ccc|ccc}
\hline\hline
\multirow{2}{*}{Ablation Target}
& \multirow{2}{*}{Method}
& \multicolumn{3}{c|}{OS}
& \multicolumn{3}{c|}{PFS}
& \multicolumn{3}{c}{DFS} \\
\cline{3-11}
& & C-index & AUROC (1 year) & AUROC (2 years)
& C-index & AUROC (1 year) & AUROC (2 years)
& C-index & AUROC (1 year) & AUROC (2 years) \\
\hline\hline


\multirow{5}{*}{\rotatebox{90}{\small Module}}
& GlowSurv (Full; Ours)
& {\large $\boldsymbol{0.689_{\scriptscriptstyle\pm 0.069}}$}
& {\large $\underline{0.721_{\scriptscriptstyle\pm 0.095}}$}
& {\large $\boldsymbol{0.717_{\scriptscriptstyle\pm 0.073}}$}
& {\large $\boldsymbol{0.663_{\scriptscriptstyle\pm 0.065}}$}
& {\large $\boldsymbol{0.708_{\scriptscriptstyle\pm 0.087}}$}
& {\large $\boldsymbol{0.702_{\scriptscriptstyle\pm 0.085}}$}
& {\large $\boldsymbol{0.703_{\scriptscriptstyle\pm 0.057}}$}
& {\large $\boldsymbol{0.749_{\scriptscriptstyle\pm 0.051}}$}
& {\large $\boldsymbol{0.726_{\scriptscriptstyle\pm 0.074}}$} \\

& w/o GeoSFM
& {\large $0.675_{\scriptscriptstyle\pm 0.061}$}
& {\large $\boldsymbol{0.733_{\scriptscriptstyle\pm 0.096}}$}
& {\large $0.688_{\scriptscriptstyle\pm 0.067}$}
& {\large $0.638_{\scriptscriptstyle\pm 0.064}$}
& {\large $0.689_{\scriptscriptstyle\pm 0.088}$}
& {\large $0.683_{\scriptscriptstyle\pm 0.072}$}
& {\large $0.667_{\scriptscriptstyle\pm 0.057}$}
& {\large $0.702_{\scriptscriptstyle\pm 0.056}$}
& {\large $\underline{0.705_{\scriptscriptstyle\pm 0.077}}$} \\

& w/o GWST
& {\large $0.673_{\scriptscriptstyle\pm 0.065}$}
& {\large $0.714_{\scriptscriptstyle\pm 0.097}$}
& {\large $0.689_{\scriptscriptstyle\pm 0.061}$}
& {\large $0.638_{\scriptscriptstyle\pm 0.064}$}
& {\large $0.683_{\scriptscriptstyle\pm 0.078}$}
& {\large $0.674_{\scriptscriptstyle\pm 0.079}$}
& {\large $0.664_{\scriptscriptstyle\pm 0.061}$}
& {\large $\underline{0.706_{\scriptscriptstyle\pm 0.044}}$}
& {\large $0.705_{\scriptscriptstyle\pm 0.068}$} \\

& w/o GWST \& GeoSFM
& {\large $\underline{0.676_{\scriptscriptstyle\pm 0.052}}$}
& {\large $0.714_{\scriptscriptstyle\pm 0.074}$}
& {\large $\underline{0.707_{\scriptscriptstyle\pm 0.056}}$}
& {\large $\underline{0.641_{\scriptscriptstyle\pm 0.059}}$}
& {\large $\underline{0.691_{\scriptscriptstyle\pm 0.082}}$}
& {\large $\underline{0.691_{\scriptscriptstyle\pm 0.068}}$}
& {\large $0.662_{\scriptscriptstyle\pm 0.063}$}
& {\large $0.697_{\scriptscriptstyle\pm 0.051}$}
& {\large $0.697_{\scriptscriptstyle\pm 0.067}$} \\

& \shortstack{w/o PPGC \& GWST \& GeoSFM\\(ABMIL)}
& {\large $0.640_{\scriptscriptstyle\pm 0.066}$}
& {\large $0.682_{\scriptscriptstyle\pm 0.104}$}
& {\large $0.674_{\scriptscriptstyle\pm 0.072}$}
& {\large $0.615_{\scriptscriptstyle\pm 0.061}$}
& {\large $0.655_{\scriptscriptstyle\pm 0.070}$}
& {\large $0.660_{\scriptscriptstyle\pm 0.074}$}
& {\large $0.640_{\scriptscriptstyle\pm 0.060}$}
& {\large $0.666_{\scriptscriptstyle\pm 0.057}$}
& {\large $0.691_{\scriptscriptstyle\pm 0.067}$} \\

\hline


\multirow{3}{*}{\rotatebox{90}{\small \shortstack{PPGC\\Prototype}}}
& $P=8$
& {\large $0.668_{\scriptscriptstyle\pm 0.064}$}
& {\large $0.705_{\scriptscriptstyle\pm 0.086}$}
& {\large $0.666_{\scriptscriptstyle\pm 0.064}$}
& {\large $0.646_{\scriptscriptstyle\pm 0.062}$}
& {\large $0.676_{\scriptscriptstyle\pm 0.068}$}
& {\large $0.678_{\scriptscriptstyle\pm 0.063}$}
& {\large $0.669_{\scriptscriptstyle\pm 0.056}$}
& {\large $0.694_{\scriptscriptstyle\pm 0.040}$}
& {\large $0.690_{\scriptscriptstyle\pm 0.058}$} \\

& $P=16$ (Ours)
& {\large $\underline{0.689_{\scriptscriptstyle\pm 0.069}}$}
& {\large $\underline{0.721_{\scriptscriptstyle\pm 0.095}}$}
& {\large $\boldsymbol{0.717_{\scriptscriptstyle\pm 0.073}}$}
& {\large $\boldsymbol{0.663_{\scriptscriptstyle\pm 0.065}}$}
& {\large $\boldsymbol{0.708_{\scriptscriptstyle\pm 0.087}}$}
& {\large $\underline{0.702_{\scriptscriptstyle\pm 0.085}}$}
& {\large $\underline{0.703_{\scriptscriptstyle\pm 0.057}}$}
& {\large $\boldsymbol{0.749_{\scriptscriptstyle\pm 0.051}}$}
& {\large $\underline{0.726_{\scriptscriptstyle\pm 0.074}}$} \\

& $P=24$
& {\large $\boldsymbol{0.691_{\scriptscriptstyle\pm 0.060}}$}
& {\large $\boldsymbol{0.723_{\scriptscriptstyle\pm 0.078}}$}
& {\large $\underline{0.704_{\scriptscriptstyle\pm 0.075}}$}
& {\large $\underline{0.657_{\scriptscriptstyle\pm 0.064}}$}
& {\large $\underline{0.704_{\scriptscriptstyle\pm 0.083}}$}
& {\large $\boldsymbol{0.711_{\scriptscriptstyle\pm 0.068}}$}
& {\large $\boldsymbol{0.706_{\scriptscriptstyle\pm 0.058}}$}
& {\large $\underline{0.742_{\scriptscriptstyle\pm 0.052}}$}
& {\large $\boldsymbol{0.736_{\scriptscriptstyle\pm 0.083}}$} \\

\hline


\multirow{5}{*}{\rotatebox{90}{\small \shortstack{coupling strength of\\ GWST $\rightarrow$ GeoSFM}}}
& $\alpha=0$
& {\large $0.673_{\scriptscriptstyle\pm 0.065}$}
& {\large $0.714_{\scriptscriptstyle\pm 0.097}$}
& {\large $0.689_{\scriptscriptstyle\pm 0.061}$}
& {\large $0.638_{\scriptscriptstyle\pm 0.064}$}
& {\large $0.681_{\scriptscriptstyle\pm 0.078}$}
& {\large $0.670_{\scriptscriptstyle\pm 0.084}$}
& {\large $0.664_{\scriptscriptstyle\pm 0.061}$}
& {\large $0.706_{\scriptscriptstyle\pm 0.044}$}
& {\large $0.687_{\scriptscriptstyle\pm 0.062}$} \\

& $\alpha=0.05$ (Ours)
& {\large $\underline{0.689_{\scriptscriptstyle\pm 0.069}}$}
& {\large $0.721_{\scriptscriptstyle\pm 0.095}$}
& {\large $\boldsymbol{0.717_{\scriptscriptstyle\pm 0.073}}$}
& {\large $\underline{0.663_{\scriptscriptstyle\pm 0.065}}$}
& {\large $\underline{0.708_{\scriptscriptstyle\pm 0.087}}$}
& {\large $\underline{0.702_{\scriptscriptstyle\pm 0.085}}$}
& {\large $\boldsymbol{0.703_{\scriptscriptstyle\pm 0.057}}$}
& {\large $\boldsymbol{0.749_{\scriptscriptstyle\pm 0.051}}$}
& {\large $\boldsymbol{0.726_{\scriptscriptstyle\pm 0.074}}$} \\

& $\alpha=0.1$
& {\large $0.684_{\scriptscriptstyle\pm 0.068}$}
& {\large $0.729_{\scriptscriptstyle\pm 0.089}$}
& {\large $\underline{0.715_{\scriptscriptstyle\pm 0.074}}$}
& {\large $\boldsymbol{0.664_{\scriptscriptstyle\pm 0.065}}$}
& {\large $\boldsymbol{0.710_{\scriptscriptstyle\pm 0.090}}$}
& {\large $\boldsymbol{0.711_{\scriptscriptstyle\pm 0.089}}$}
& {\large $\underline{0.695_{\scriptscriptstyle\pm 0.061}}$}
& {\large $\underline{0.735_{\scriptscriptstyle\pm 0.065}}$}
& {\large $\underline{0.722_{\scriptscriptstyle\pm 0.079}}$} \\

& $\alpha=0.2$
& {\large $\underline{0.689_{\scriptscriptstyle\pm 0.065}}$}
& {\large $\underline{0.736_{\scriptscriptstyle\pm 0.087}}$}
& {\large $0.709_{\scriptscriptstyle\pm 0.074}$}
& {\large $\underline{0.662_{\scriptscriptstyle\pm 0.063}}$}
& {\large $\underline{0.707_{\scriptscriptstyle\pm 0.079}}$}
& {\large $\underline{0.705_{\scriptscriptstyle\pm 0.086}}$}
& {\large $0.693_{\scriptscriptstyle\pm 0.060}$}
& {\large $\boldsymbol{0.742_{\scriptscriptstyle\pm 0.048}}$}
& {\large $0.719_{\scriptscriptstyle\pm 0.066}$} \\

& $\alpha=0.5$
& {\large $\boldsymbol{0.691_{\scriptscriptstyle\pm 0.063}}$}
& {\large $\boldsymbol{0.737_{\scriptscriptstyle\pm 0.092}}$}
& {\large $0.705_{\scriptscriptstyle\pm 0.078}$}
& {\large $0.661_{\scriptscriptstyle\pm 0.062}$}
& {\large $0.701_{\scriptscriptstyle\pm 0.080}$}
& {\large $0.697_{\scriptscriptstyle\pm 0.084}$}
& {\large $0.694_{\scriptscriptstyle\pm 0.064}$}
& {\large $0.740_{\scriptscriptstyle\pm 0.060}$}
& {\large $0.718_{\scriptscriptstyle\pm 0.082}$} \\

\hline\hline
\end{tabular}%
}
\end{table*}

\begin{figure*}[t]
    \centering
	\includegraphics[width=\textwidth]{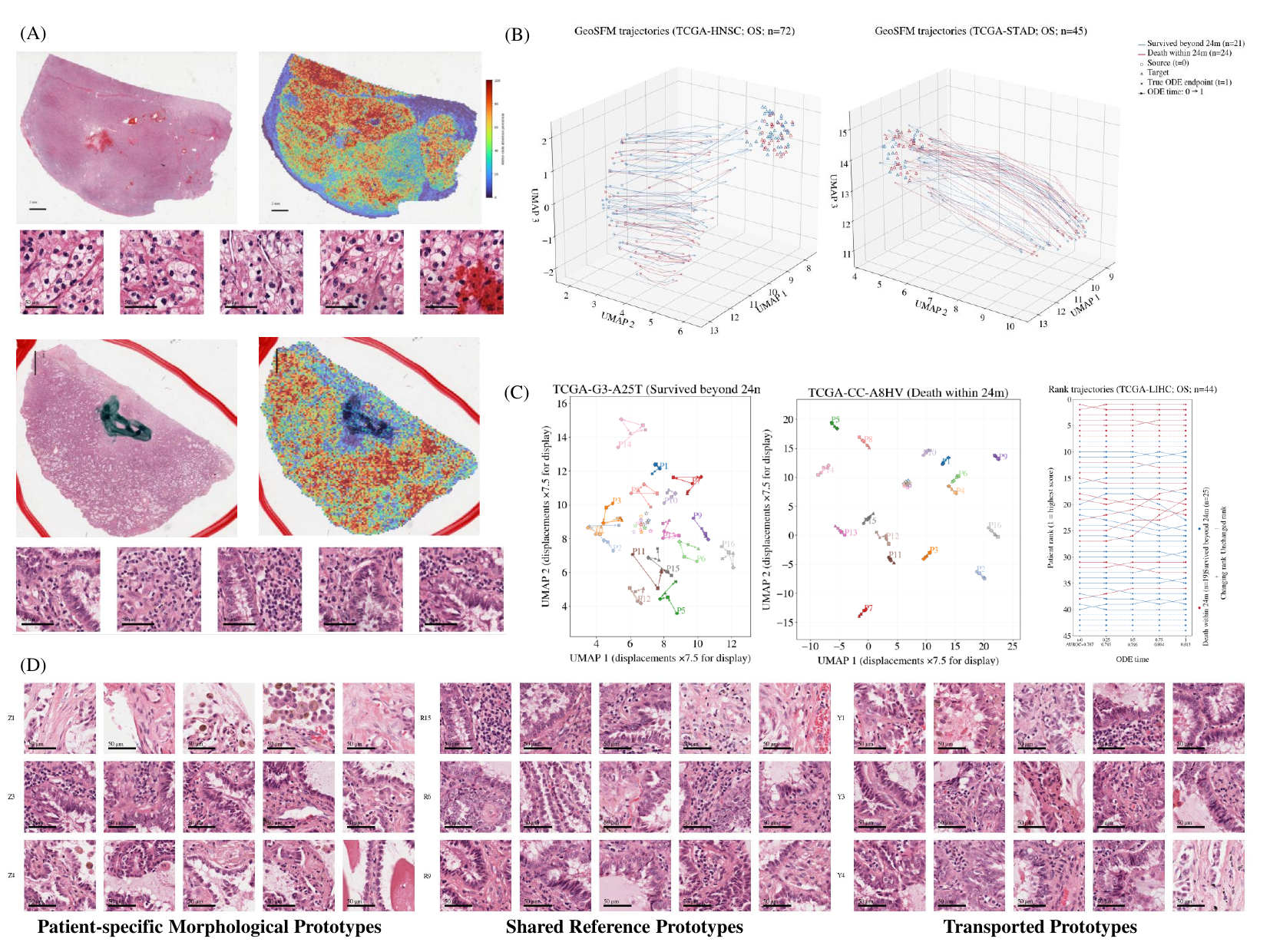}
    \caption{GlowSurv interpretability. (A) WSIs, attention maps, and representative patches: KIRC (top), LUAD (bottom). (B) GeoSFM trajectories: HNSC (left), STAD (right). (C) LIHC prototype trajectories (left/middle; displacement ×7.5) and patient ranks (right), colored by 24-month OS. (D) Representative patches for selected Z, R, and Y prototypes (left to right).}
    \label{fig:vis}
\end{figure*}

\paragraph{Prognosis prediction performance}
As summarized in Table 1, GlowSurv achieves the strongest performance across five TCGA cohorts and three survival endpoints, outperforming conventional pooling and feature-based MIL methods. Notably, it achieves the highest C-index in 14 out of 15 cohort-endpoint settings, demonstrating robustness across overall survival (OS), progression-free survival (PFS), and disease-free survival (DFS). The improvements are evident over prototype- and cluster-based methods, suggesting that summarizing morphological patterns into representative prototypes alone is insufficient to fully capture their higher-order relational structures. Furthermore, GlowSurv improves upon the OT-based baselines, including OTSurv and MMP-OT, highlighting the benefit of explicitly aligning patient-specific relational geometry with a shared reference prototype space. By integrating Gromov--Wasserstein relational alignment with structure-guided flow matching, GlowSurv establishes structured cross-patient morphological correspondences while generating complementary representations for survival estimation. These results demonstrate the effectiveness of relational prototype transport and GW-guided generative modeling for multi-slide histopathology survival prediction. See details in Appendix Sec.~\ref{sm_comparison_study}.

\paragraph{Robustness evaluation}
To evaluate cross-cohort generalizability, TCGA-trained GlowSurv models are directly transferred to CPTAC cohorts (HNSC, KIRC, and LUAD) without fine-tuning. As reported in Appendix Sec.~\ref{sm_robust_evaluation}, external evaluation covers six cohort-endpoint settings across OS and PFS. Notably, CPTAC-KIRC achieves C-indices of 0.7395 and 0.7440 for OS and PFS, respectively. These results support the cross-cohort transferability and prognostic robustness of GlowSurv.

\subsection{Ablation and Analysis}

\paragraph{Ablation Overview.}
We conduct ablation studies to investigate three aspects of GlowSurv: module effectiveness, the number of prototypes in PPGC, and the coupling strength between GWST and GeoSFM. Specifically, we evaluate the individual and joint contributions of PPGC, GWST, and GeoSFM using ABMIL as the baseline, with prototype numbers $P \in \{8,16,24\}$ and coupling coefficients $\alpha \in \{0,0.05,0.1,0.2,0.5\}$. All configurations are evaluated across five TCGA cohorts using OS, PFS, and DFS. See details in Appendix Sec.~\ref{sm_ablation}.

\paragraph{Effects of Individual and Combined Modules.}
As shown in Table~\ref{tab:ablation}, GlowSurv outperforms the ABMIL baseline, achieving C-index improvements of 0.049, 0.048, and 0.063 for OS, PFS, and DFS, respectively. Removing GWST decreases the C-index by 0.016, 0.025, and 0.039 across the three endpoints, demonstrating the importance of Gromov--Wasserstein relational alignment. Similarly, removing GeoSFM reduces the C-index by 0.014, 0.025, and 0.036, respectively, with the 1-year DFS AUROC decreasing from 0.749 to 0.702. When GWST and GeoSFM are removed simultaneously, the C-index decreases by 0.013, 0.022, and 0.041 for OS, PFS, and DFS, respectively. These results highlight the complementary benefits of relational geometric alignment and flow-based representation learning for patient-level survival prediction.

\paragraph{Effects of Prototype Number.}
We investigate the number of prototypes $P \in \{8,16,24\}$ in PPGC. Overall, $P=16$ provides balanced performance across the three survival endpoints, achieving C-indices of 0.689, 0.663, and 0.703 for OS, PFS, and DFS, respectively. It also achieves the highest PFS C-index (0.663) and DFS 1-year AUROC (0.749). Although $P=24$ performs slightly better on individual metrics, including OS and DFS C-indices, $P=16$ offers a balanced configuration and is adopted in GlowSurv.

\paragraph{Effects of Coupling Strength.}
We investigate the coupling coefficient $\alpha \in \{0,0.05,0.1,0.2,0.5\}$ to evaluate the influence of GWST structural priors on GeoSFM. Our configuration ($\alpha=0.05$) achieves the highest DFS C-index (0.703), DFS 1-year AUROC (0.749), and DFS 2-year AUROC (0.726), while maintaining competitive performance across OS and PFS. Larger coupling strengths improve selected metrics, including OS C-index at $\alpha=0.5$ and PFS C-index at $\alpha=0.1$. Overall, $\alpha=0.05$ provides balanced performance across the three endpoints, supporting relatively weak structural coupling in GlowSurv.

\paragraph{Interpretability and Geometry Analysis.}
As shown in Fig.~\ref{fig:vis}, we visualize the interpretability and geometric transport behavior of GlowSurv across TCGA cohorts. In representative high-risk KIRC and LUAD cases (Fig.~\ref{fig:vis}(A)), attention maps highlight prognostically relevant tissue regions, illustrated by top-ranked patches. Patient-level GeoSFM trajectories in HNSC and STAD (Fig.~\ref{fig:vis}(B)) demonstrate progressive transport toward GW-guided endpoints while preserving outcome-associated heterogeneity. Prototype trajectories in LIHC (Fig.~\ref{fig:vis}(C)) further show all 16 patient-specific prototypes evolving toward shared reference geometry, accompanied by evolving risk rankings and increasing time-dependent AUC. Finally, representative LUAD patches (Fig.~\ref{fig:vis}(D)) illustrate three morphological representations: patient-specific prototypes (Z) capture individual morphological patterns, shared reference prototypes (R) establish population-level structure, and transported prototypes (Y) integrate both through GW-guided correspondence. Together, these visualizations demonstrate interpretable patient-conditioned geometric transport and its association with improved prognostic discrimination. See details in Appendix Sec.~\ref{sm_vis}.

\section{Conclusion}
\label{sec:conclusion}

We present GlowSurv, a Gromov--Wasserstein geometric flow
framework that advances WSI prognosis toward explicit
patient--population relational geometry. By jointly
constructing patient-specific morphological prototypes and
a shared population-level reference, GlowSurv establishes
a geometric representation of both individual heterogeneity
and cross-patient structural correspondence. Building on
this, Gromov--Wasserstein relational transport
is integrated with entropic optimal transport to establish
geometry-aware Schr\"odinger transport endpoints, which
are incorporated into patient-conditioned
continuous flow matching to model morphological
transformations toward the population reference.
This integration connects relational geometry, stochastic
transport, and continuous dynamics for patient-level representation learning.
Beyond survival prediction, the proposed geometric
transport formulation offers a potential foundation for
other computational pathology tasks, including
whole-slide image classification and patient-level
disease characterization.

\newpage

\section*{LLM Usage Statement}
ChatGPT (OpenAI) was used to assist with manuscript
language editing, preliminary figure and table drafting,
and code development. All AI-assisted outputs were
reviewed, revised, and verified by the authors, who
take full responsibility for the final manuscript,
figures, and experimental results.

{
    \small
    \bibliographystyle{ieeenat_fullname}
    \bibliography{main}
}


\clearpage

\setcounter{page}{1}

\maketitlesupplementary

\renewcommand{\thesection}{\Alph{section}}
\renewcommand{\thesubsection}{\thesection.\arabic{subsection}}
\setcounter{table}{0}
\renewcommand{\thetable}{S\arabic{table}}

\setcounter{section}{0}

\section{Additional Methodological Details}
\label{sm_methods}

\subsection{Patient--Population Geometric Coupling}
\label{sm_ppgc}

PPGC operates on patient-level bags formed by jointly collecting patches from all available WSIs. For a batch of $B$ patients, the padded input has shape $B\times S\times N\times D$, where $S$ and $N$ denote the maximum slide and patch counts within the batch. The slide and patch masks are combined before aggregation, so that only valid patches contribute to the patient representation. No spatial coordinates are used. The patch projection consists of a linear layer from $D$ to $d=256$, followed by GELU, dropout ($0.25$), and layer normalization.

We use $P=16$ learnable queries $Q\in\mathbb{R}^{P\times d}$, together with separate linear key and value projections. Both queries and keys are $\ell_2$-normalized before their dot products are scaled by $1/\sqrt{d}$. The masked softmax is taken over valid patches independently for each query, producing $P$ patient-specific prototype tokens $Z_i\in\mathbb{R}^{P\times d}$. In parallel, the gated-attention module from the MIL baseline computes patch-level attention scores using tanh and sigmoid gates. Softmax-normalized attention weights aggregate all valid patches into a single $d$-dimensional bag vector. Adding this vector to the mean of the prototype tokens, followed by layer normalization, gives the patient representation $h_i$ defined in the main paper.

The population reference $R\in\mathbb{R}^{P\times d}$ is a learnable parameter shared by all patients. It is initialized independently of the patient-specific queries and updated jointly with the remaining network parameters. Patient prototypes retain the input-dependent morphological configuration, whereas $R$ provides a common reference for geometric matching across patients.

\subsection{Gromov--Wasserstein Stochastic Transport}
\label{sm_gwst}

\paragraph{Relational coupling and geometric representation.}
The patient and reference distance matrices $C_i$ and $C_R$ are computed from pairwise squared Euclidean distances between individually $\ell_2$-normalized prototypes, as defined in the main paper. Their uniform marginal distributions are $a=b=\mathbf{1}_P/P$. For each patient, we obtain $\Pi_i^{\mathrm{GW}}\in\mathbb{R}^{P\times P}$ with the squared-loss Gromov--Wasserstein solver in POT, using at most 80 iterations. The solver is applied independently to each patient and recomputed at every forward pass. Its coupling is treated as fixed during backpropagation; no gradient is propagated through the solver iterations.

The aligned reference tokens and the geometry-enriched patient representation are computed as
\begin{equation}
\begin{aligned}
A_i^{\mathrm{GW}} &= \Pi_i^{\mathrm{GW}}R,\\
h_i^{\mathrm{GW}} &= g_{\mathrm{GW}}\!\left(\frac{1}{P}\sum_{p=1}^{P}\frac{A_{ip}^{\mathrm{GW}}+z_{ip}}{2}\right),
\end{aligned}
\label{eq:sm_gw_embedding}
\end{equation}
where $g_{\mathrm{GW}}$ is a linear layer ($256\!\to\!256$), GELU, dropout, and layer normalization. The coupling retains its joint probability mass, with row and column sums equal to $1/P$; the aligned tokens are not renormalized row-wise.

The auxiliary geometric objective combines the squared GW structural discrepancy, evaluated on the current distance matrices with the coupling held fixed, and a prototype alignment penalty:
\begin{equation}
\mathcal{L}_{\mathrm{geom}}=
\tfrac{1}{2}\mathcal{D}_{\mathrm{GW}}(C_i,C_R;\Pi_i^{\mathrm{GW}})
+\tfrac{1}{2}\operatorname{MSE}(A_i^{\mathrm{GW}},Z_i),
\label{eq:sm_gw_loss}
\end{equation}
with the GW term averaged across patients. Although $\Pi_i^{\mathrm{GW}}$ is detached, the distance matrices and aligned reference tokens remain connected to the learnable prototypes, allowing the geometric objective and survival loss to update the corresponding representations.

\paragraph{Geometry-aware endpoint coupling.}
The entropic plan $\Pi_i^{\mathrm{entropic}}$ in Eq.~\eqref{eq:entropic_ot} is computed by POT's log-domain Sinkhorn solver with regularization $\varepsilon=0.05$ and at most 100 iterations. Its squared Euclidean cost is evaluated between normalized patient and reference prototypes and detached before solving. Both the entropic and GW plans use the same prototype ordering and uniform marginals. Their convex mixture follows Eq.~\eqref{eq:guided_transport}, with a final GW guidance coefficient of $\alpha=0.05$. During training, the effective coefficient increases linearly over the first five epochs,
\begin{equation}
\alpha_e=0.05\min\left(1,\frac{e}{5}\right),
\label{eq:sm_alpha_schedule}
\end{equation}
where $e$ is the one-based epoch index. Validation and inference use $\alpha=0.05$. This mixture modifies the endpoint correspondence rather than introducing a separate transport network. The coupling remains a joint transport plan and is not converted to a row-stochastic assignment matrix.

\subsection{Geometric Schr\"odinger Flow Matching}
\label{sm_geosfm}

\paragraph{Conditional path and velocity field.}
GeoSFM uses a single conditional flow-matching network. The coupling-weighted target $Y_i=\Pi_i^{\mathrm{guided}}R$ and the noise-perturbed patient source $X_{i,0}$ follow Eq.~\eqref{eq:flow_endpoints}. The Gaussian perturbation has unit standard deviation and is sampled independently at each prototype position. We use the conditional optimal-transport probability path implemented by \texttt{CondOTProbPath}, with a uniformly sampled time $t\in[0,1]$. The resulting interpolated state and conditional velocity target follow Eq.~\eqref{eq:flow_interpolation}.

The velocity field receives the current state, patient representation, and time. The patient representation is first passed through a $256\!\to\!256$ linear layer, SiLU, and dropout, then broadcast across the $P$ prototype positions. Concatenating the 256-dimensional state, 256-dimensional condition, and scalar time gives a 513-dimensional input to the velocity network. The network consists of linear layers of widths $513\!\to\!256\!\to\!256\!\to\!256$, with SiLU after the first two layers and dropout after the first activation. Its output has the same shape as the prototype state, and the training loss is the mean squared error against the conditional path velocity in Eq.~\eqref{eq:geosfm_loss}. The endpoint coupling is computed outside the automatic differentiation graph; the velocity-field parameters are optimized through the flow-matching loss.

\paragraph{Differentiable flow integration and survival prediction.}
For representation generation, a fresh Gaussian sample is added to the patient representation and broadcast over $P$ positions. We apply three explicit Euler steps with step size $1/3$:
\begin{equation}
Z_i^{(k+1)}=Z_i^{(k)}+\frac{1}{3}
 v_\theta\!\left(Z_i^{(k)},\frac{k}{3},h_i\right),
\quad k=0,1,2.
\label{eq:sm_euler}
\end{equation}
The final states are averaged over the prototype dimension and projected through a $256\!\to\!256$ linear layer, GELU, and layer normalization to produce $h_i^{\mathrm{GeoSFM}}$. The Euler updates are differentiable, so survival supervision also reaches the velocity field through the generated representation.

The three 256-dimensional vectors $h_i$, $h_i^{\mathrm{GW}}$, and $h_i^{\mathrm{GeoSFM}}$ are concatenated and passed through a $768\!\to\!256$ linear layer, GELU, dropout ($0.25$), and layer normalization. A final linear layer maps the fused representation to one continuous log-risk score. Training uses the Cox negative partial log-likelihood with Efron's treatment of tied event times, together with the two auxiliary terms in Eq.~\eqref{eq:total_loss}. Both auxiliary coefficients are $0.1$. The best checkpoint is selected by validation concordance index.

\section{Experimental Settings and Implementation Details}
\label{sm_experiments}

\subsection{Datasets and Survival Endpoints}
\label{sm_datasets}

We evaluate GlowSurv on five cohorts from The Cancer Genome Atlas (TCGA): head and neck squamous cell carcinoma (HNSC), kidney renal clear cell carcinoma (KIRC), liver hepatocellular carcinoma (LIHC), lung adenocarcinoma (LUAD), and stomach adenocarcinoma (STAD). The patient and whole-slide image (WSI) inventories for all cohorts are summarized in Table~\ref{tab:sm_cohort_inventory}. Overall survival (OS), progression-free survival (PFS), and disease-free survival (DFS) are considered as separate prognostic endpoints. Each prediction is made at the patient level using the available histology slides associated with that patient.

External evaluation is performed on three Clinical Proteomic Tumor Analysis Consortium (CPTAC) cohorts: head and neck squamous cell carcinoma (HNSCC), clear cell renal cell carcinoma (CCRCC), and lung adenocarcinoma (LUAD), corresponding to TCGA-HNSC, TCGA-KIRC, and TCGA-LUAD, respectively. Both OS and PFS are evaluated. The models trained on the corresponding TCGA cohorts are directly evaluated on CPTAC without additional parameter updates. Follow-up times are expressed in months; CPTAC follow-up times recorded in days are converted using $365.25/12$ days per month. The cohort inventory counts describe the available histology collections rather than the endpoint-specific number of evaluable patients.

\begin{table}[t]
\centering
\caption{Patient and WSI inventories of the TCGA and CPTAC cohorts. Counts represent the available histology collections and are not endpoint-specific.}
\label{tab:sm_cohort_inventory}
\small
\setlength{\tabcolsep}{5pt}
\begin{tabular}{lrrl}
\hline
Cohort & Patients & WSIs & Endpoints \\
\hline
TCGA-HNSC  & 442 & 464 & OS/PFS/DFS \\
TCGA-KIRC  & 510 & 516 & OS/PFS/DFS \\
TCGA-LIHC  & 358 & 366 & OS/PFS/DFS \\
TCGA-LUAD  & 462 & 525 & OS/PFS/DFS \\
TCGA-STAD  & 355 & 379 & OS/PFS/DFS \\
\hline
TCGA total & 2,127 & 2,250 & --- \\
\hline
CPTAC-HNSCC & 108 & 378 & OS/PFS \\
CPTAC-CCRCC & 103 & 365 & OS/PFS \\
CPTAC-LUAD  & 106 & 498 & OS/PFS \\
\hline
CPTAC total & 317 & 1,241 & --- \\
\hline
\end{tabular}
\end{table}

\subsection{Implementation and Training Protocol}
\label{sm_implementation}

We use pre-extracted patch representations from the UNI2-h pathology foundation model [1]. The pretrained encoder is available from \url{https://huggingface.co/MahmoodLab/UNI2-h}, and the corresponding TCGA and CPTAC feature archives are distributed at \url{https://huggingface.co/datasets/MahmoodLab/UNI2-h-features}. Each patch is represented by a 1,536-dimensional feature vector. The feature encoder remains frozen during survival-model training. For each patient, GlowSurv jointly aggregates patch features across the available WSIs, using slide- and patch-level masks to exclude padding. Spatial coordinates are not used as model inputs.

GlowSurv uses a hidden dimension of 256, 16 patient-specific prototype queries, 16 shared population reference prototypes, and dropout of $0.25$. The Gromov--Wasserstein solver runs for at most 80 iterations. Entropic transport uses log-domain Sinkhorn iterations, with regularization $\varepsilon=0.05$ and a maximum of 100 iterations. The GW contribution to the combined coupling is increased linearly over the first five epochs to $\alpha=0.05$. The GeoSFM velocity network has a hidden dimension of 256, and its generated representation is obtained with three explicit Euler steps. The three patient-level branches are fused into a 256-dimensional representation for Cox risk prediction. Further architectural details are provided in Appendix Sec.~\ref{sm_methods}.

Training uses AdamW with a learning rate of $2\times10^{-4}$ and weight decay of $10^{-5}$. The batch size is four patients, and training runs for a maximum of 100 epochs. Gradients are clipped to a maximum norm of $1.0$. The training objective combines the Cox negative partial log-likelihood, using Efron's approximation for tied event times [2], with geometric and flow-matching losses weighted by $\lambda_{\mathrm{geom}}=\lambda_{\mathrm{FM}}=0.1$. Early stopping is based on validation C-index, with a patience of 15 epochs and a minimum improvement threshold of $10^{-4}$. The checkpoint achieving the highest validation C-index is retained.

\subsection{Evaluation Metrics}
\label{sm_metrics}

We assess prognostic discrimination using the concordance index (C-index) [3] and time-dependent areas under the receiver operating characteristic curve (AUROC) at 12 and 24 months [4]. The C-index is computed from patient-level risk scores, observed follow-up times, and event indicators using \texttt{torchsurv.metrics.cindex.ConcordanceIndex}. It quantifies the concordance between predicted risk ordering and observed survival ordering among comparable patient pairs.

Time-dependent AUROC measures the discrimination of patient-level risk scores at a specified follow-up horizon. Under the cumulative/dynamic definition, cases are patients who experience the event by the evaluation time, while controls are patients whose observed follow-up extends beyond that time. We report AUROC at one and two years separately for each survival endpoint. Higher C-index and AUROC indicate better prognostic discrimination.

\section{Details of Comparison Study}
\label{sm_comparison_study}

\subsection{Baseline Models and Survival Adaptation}
\label{sm_baselines}

We compare GlowSurv with nine multiple instance learning (MIL) baselines spanning four types of aggregation: fixed pooling (MaxMIL), feature-based aggregation (ABMIL, TransMIL, and DSMIL), prototype- or cluster-based aggregation (CLAM, MiCo-MIL, and cDP-MIL), and transport-based aggregation (OTSurv and MMP-OT). The comparison retains the characteristic aggregation mechanism of each method while adapting its output to patient-level survival prediction.

For ABMIL, CLAM, DSMIL, TransMIL, MiCo-MIL, and cDP-MIL, we use their corresponding MIL architectures with a scalar output interpreted as the patient's continuous log-risk. Rather than treating survival as a classification problem, these models are optimized using the Cox negative partial log-likelihood. For CLAM, the instance-level classification branch is disabled in the survival adaptation. MiCo-MIL uses 64 morphological clusters and three enhancement modules, while cDP-MIL retains its native continuous score as the Cox risk output. Because the latter can produce large-magnitude negative scores, its Cox objective is evaluated using a numerically stable log-domain implementation of Efron's approximation, without clipping or rescaling the predicted risks.

OTSurv is implemented using its native model with 16 prototypes, a 256-dimensional hidden representation, and dropout of 0.25. Its original heterogeneity-aware optimal transport (HOT) scheduling is retained within the patient-level survival adapter. MMP-OT is evaluated in a histology-only configuration, without transcriptomic inputs. It constructs 16 fixed OT reference prototypes using mini-batch $k$-means on histological patch features and computes OT-based histology tokens with Euclidean transport cost, entropic regularization of 1.0, and up to 100 iterations. The resulting tokens are processed by the native histology projection and attention components, followed by a scalar Cox risk head. Thus, the two transport-based baselines retain their respective transport mechanisms rather than being replaced by a generic attention-based aggregator.

\subsection{Training and Comparison Protocol}
\label{sm_comparison_protocol}

All compared methods operate on frozen, 1,536-dimensional UNI2-h patch features. Features from the available WSIs of a patient are aggregated into a patient-level input, and predictions are made at the patient level. The original aggregation architectures are preserved wherever applicable, with the prediction layer adapted to produce a single continuous risk score. No geometric or flow-matching auxiliary losses from GlowSurv are added to the baseline objectives.

All methods are trained using AdamW optimization with a learning rate of $2\times10^{-4}$, weight decay of $10^{-5}$, and a batch size of four patients. Training is limited to 100 epochs, with gradient clipping at a maximum norm of 1.0. The Cox objective uses Efron's treatment of tied event times. Early stopping monitors validation C-index with a patience of 15 epochs and a minimum improvement threshold of $10^{-4}$; the checkpoint with the highest validation C-index is retained. Model-specific operations, including OTSurv's transport schedule and MMP-OT's fixed-token construction, follow the adaptations described above.

The principal comparison reports patient-level C-index and time-dependent AUROC at one and two years, as defined in Appendix Sec.~\ref{sm_metrics}. The corresponding primary results are presented in the main paper; additional exploratory metrics are provided in Sec.~\ref{sm_exploratory_comparison}.

\begin{table*}[!htbp]
\centering
\caption{Exploratory prognostic comparison on five TCGA cohorts across three survival endpoints. HR denotes hazard ratio, and AUROC is evaluated at three years. Values are mean $\pm$ standard deviation across repeated evaluations.}
\label{tab:glowsurv_exploratory}
\setlength{\tabcolsep}{3.5pt}
\renewcommand{\arraystretch}{1.12}
\resizebox{\textwidth}{!}{%
\begin{tabular}{c|l|cc|cc|cc}
\hline\hline
\multirow{2}{*}{Dataset} & \multirow{2}{*}{Method} & \multicolumn{2}{c|}{OS} & \multicolumn{2}{c|}{PFS} & \multicolumn{2}{c}{DFS} \\
\cline{3-8}
 & & HR & AUROC (3 years) & HR & AUROC (3 years) & HR & AUROC (3 years) \\
\hline\hline
\multirow{10}{*}{\rotatebox{90}{TCGA-HNSC}} & MaxMIL & $1.548\pm 0.181$ & $0.568\pm 0.081$ & $1.224\pm 0.157$ & $0.586\pm 0.026$ & $1.161\pm 0.349$ & $0.551\pm 0.110$ \\
 & ABMIL & $1.709\pm 0.365$ & $0.661\pm 0.042$ & $1.513\pm 0.315$ & $0.638\pm 0.031$ & $2.090\pm 0.131$ & $0.657\pm 0.041$ \\
 & TransMIL & $1.903\pm 0.181$ & $0.644\pm 0.021$ & $1.722\pm 0.532$ & $0.620\pm 0.080$ & $1.907\pm 0.301$ & $0.677\pm 0.006$ \\
 & DSMIL & $1.207\pm 0.349$ & $0.526\pm 0.046$ & $1.625\pm 0.555$ & $0.565\pm 0.043$ & $2.242\pm 1.050$ & $0.604\pm 0.086$ \\
 & CLAM & $2.066\pm 0.286$ & $0.681\pm 0.028$ & $1.649\pm 0.166$ & $0.650\pm 0.043$ & $1.984\pm 0.184$ & $0.645\pm 0.029$ \\
 & MICO-MIL & $1.537\pm 0.094$ & $0.619\pm 0.036$ & $1.516\pm 0.494$ & $0.604\pm 0.010$ & $2.259\pm 0.340$ & $0.651\pm 0.044$ \\
 & CDP-MIL & $1.066\pm 0.226$ & $0.467\pm 0.121$ & $1.054\pm 0.115$ & $0.451\pm 0.046$ & $1.051\pm 0.431$ & $0.473\pm 0.091$ \\
 & OTSurv & $1.799\pm 0.595$ & $0.628\pm 0.081$ & $1.633\pm 0.731$ & $0.589\pm 0.048$ & $1.939\pm 0.244$ & $0.657\pm 0.063$ \\
 & MMP-OT & $1.756\pm 0.351$ & $0.628\pm 0.018$ & $1.446\pm 0.273$ & $0.617\pm 0.024$ & $2.171\pm 0.619$ & $0.622\pm 0.012$ \\
 & GlowSurv (Ours) & $1.842\pm 0.440$ & $0.657\pm 0.036$ & $2.113\pm 0.432$ & $0.648\pm 0.053$ & $2.707\pm 1.607$ & $0.691\pm 0.041$ \\
\hline
\multirow{10}{*}{\rotatebox{90}{TCGA-KIRC}} & MaxMIL & $1.786\pm 0.137$ & $0.576\pm 0.058$ & $2.009\pm 0.173$ & $0.649\pm 0.027$ & $2.048\pm 0.347$ & $0.639\pm 0.019$ \\
 & ABMIL & $3.776\pm 1.151$ & $0.740\pm 0.024$ & $2.829\pm 1.028$ & $0.770\pm 0.043$ & $5.329\pm 3.109$ & $0.801\pm 0.033$ \\
 & TransMIL & $3.540\pm 0.340$ & $0.721\pm 0.035$ & $3.191\pm 1.575$ & $0.726\pm 0.081$ & $3.915\pm 0.593$ & $0.773\pm 0.034$ \\
 & DSMIL & $2.386\pm 0.625$ & $0.692\pm 0.003$ & $2.512\pm 0.732$ & $0.703\pm 0.023$ & $2.440\pm 0.960$ & $0.689\pm 0.056$ \\
 & CLAM & $3.258\pm 0.648$ & $0.728\pm 0.038$ & $3.619\pm 1.524$ & $0.752\pm 0.071$ & $4.784\pm 1.316$ & $0.782\pm 0.038$ \\
 & MICO-MIL & $3.842\pm 0.367$ & $0.742\pm 0.025$ & $3.162\pm 0.924$ & $0.740\pm 0.039$ & $5.569\pm 1.499$ & $0.810\pm 0.023$ \\
 & CDP-MIL & $1.597\pm 0.561$ & $0.592\pm 0.047$ & $1.651\pm 0.275$ & $0.594\pm 0.042$ & $2.492\pm 1.027$ & $0.621\pm 0.090$ \\
 & OTSurv & $2.244\pm 0.706$ & $0.712\pm 0.011$ & $2.727\pm 0.992$ & $0.717\pm 0.072$ & $3.955\pm 0.921$ & $0.735\pm 0.050$ \\
 & MMP-OT & $3.677\pm 0.374$ & $0.717\pm 0.051$ & $3.678\pm 2.527$ & $0.711\pm 0.067$ & $4.455\pm 0.255$ & $0.770\pm 0.036$ \\
 & GlowSurv (Ours) & $3.961\pm 0.659$ & $0.763\pm 0.094$ & $5.551\pm 0.842$ & $0.813\pm 0.019$ & $9.043\pm 6.402$ & $0.834\pm 0.036$ \\
\hline
\multirow{10}{*}{\rotatebox{90}{TCGA-LIHC}} & MaxMIL & $3.248\pm 1.037$ & $0.717\pm 0.065$ & $1.303\pm 0.275$ & $0.622\pm 0.028$ & $1.441\pm 0.346$ & $0.733\pm 0.126$ \\
 & ABMIL & $2.508\pm 0.620$ & $0.759\pm 0.058$ & $1.685\pm 0.766$ & $0.660\pm 0.035$ & $1.772\pm 0.425$ & $0.659\pm 0.034$ \\
 & TransMIL & $3.007\pm 0.989$ & $0.783\pm 0.042$ & $1.543\pm 0.408$ & $0.677\pm 0.062$ & $1.280\pm 0.344$ & $0.608\pm 0.014$ \\
 & DSMIL & $2.784\pm 0.694$ & $0.767\pm 0.050$ & $1.358\pm 0.357$ & $0.613\pm 0.084$ & $1.482\pm 0.568$ & $0.568\pm 0.028$ \\
 & CLAM & $3.152\pm 1.229$ & $0.769\pm 0.026$ & $1.772\pm 0.810$ & $0.657\pm 0.124$ & $1.241\pm 0.150$ & $0.613\pm 0.034$ \\
 & MICO-MIL & $3.090\pm 1.140$ & $0.761\pm 0.029$ & $2.177\pm 1.071$ & $0.699\pm 0.066$ & $1.564\pm 0.511$ & $0.575\pm 0.048$ \\
 & CDP-MIL & $2.470\pm 0.250$ & $0.633\pm 0.120$ & $1.048\pm 0.240$ & $0.497\pm 0.034$ & $1.121\pm 0.322$ & $0.565\pm 0.037$ \\
 & OTSurv & $2.739\pm 0.284$ & $0.760\pm 0.024$ & $1.845\pm 0.716$ & $0.663\pm 0.105$ & $1.815\pm 0.895$ & $0.658\pm 0.133$ \\
 & MMP-OT & $2.262\pm 0.271$ & $0.776\pm 0.007$ & $1.872\pm 0.764$ & $0.586\pm 0.103$ & $1.518\pm 0.147$ & $0.624\pm 0.050$ \\
 & GlowSurv (Ours) & $4.331\pm 0.462$ & $0.800\pm 0.038$ & $2.348\pm 0.124$ & $0.745\pm 0.078$ & $2.300\pm 0.524$ & $0.699\pm 0.067$ \\
\hline
\multirow{10}{*}{\rotatebox{90}{TCGA-LUAD}} & MaxMIL & $1.016\pm 0.064$ & $0.548\pm 0.045$ & $1.183\pm 0.259$ & $0.523\pm 0.090$ & $1.518\pm 0.249$ & $0.587\pm 0.041$ \\
 & ABMIL & $1.967\pm 0.752$ & $0.542\pm 0.100$ & $1.431\pm 0.198$ & $0.564\pm 0.058$ & $1.700\pm 0.202$ & $0.598\pm 0.052$ \\
 & TransMIL & $1.827\pm 0.303$ & $0.589\pm 0.081$ & $1.359\pm 0.214$ & $0.575\pm 0.102$ & $1.694\pm 0.281$ & $0.589\pm 0.035$ \\
 & DSMIL & $1.760\pm 0.790$ & $0.547\pm 0.087$ & $1.540\pm 0.154$ & $0.575\pm 0.013$ & $1.208\pm 0.167$ & $0.522\pm 0.098$ \\
 & CLAM & $1.934\pm 0.132$ & $0.568\pm 0.100$ & $1.758\pm 0.394$ & $0.569\pm 0.026$ & $1.776\pm 0.261$ & $0.600\pm 0.072$ \\
 & MICO-MIL & $1.770\pm 0.235$ & $0.599\pm 0.031$ & $1.760\pm 0.326$ & $0.609\pm 0.118$ & $1.540\pm 0.753$ & $0.577\pm 0.036$ \\
 & CDP-MIL & $1.469\pm 0.181$ & $0.523\pm 0.084$ & $1.183\pm 0.118$ & $0.502\pm 0.079$ & $1.077\pm 0.409$ & $0.494\pm 0.174$ \\
 & OTSurv & $1.467\pm 0.303$ & $0.550\pm 0.009$ & $1.324\pm 0.184$ & $0.553\pm 0.064$ & $1.337\pm 0.250$ & $0.553\pm 0.069$ \\
 & MMP-OT & $1.839\pm 0.438$ & $0.624\pm 0.092$ & $1.774\pm 0.372$ & $0.629\pm 0.060$ & $1.725\pm 0.137$ & $0.534\pm 0.031$ \\
 & GlowSurv (Ours) & $2.370\pm 0.728$ & $0.664\pm 0.097$ & $1.667\pm 0.314$ & $0.595\pm 0.047$ & $2.833\pm 1.180$ & $0.657\pm 0.088$ \\
\hline
\multirow{10}{*}{\rotatebox{90}{TCGA-STAD}} & MaxMIL & $1.370\pm 0.257$ & $0.584\pm 0.022$ & $1.164\pm 0.166$ & $0.579\pm 0.038$ & $1.942\pm 0.320$ & $0.459\pm 0.080$ \\
 & ABMIL & $1.424\pm 0.018$ & $0.559\pm 0.094$ & $1.610\pm 0.396$ & $0.636\pm 0.132$ & $3.037\pm 2.534$ & $0.642\pm 0.169$ \\
 & TransMIL & $1.576\pm 0.376$ & $0.591\pm 0.138$ & $2.154\pm 0.235$ & $0.602\pm 0.130$ & $2.662\pm 1.128$ & $0.630\pm 0.109$ \\
 & DSMIL & $1.548\pm 0.329$ & $0.507\pm 0.048$ & $1.586\pm 0.372$ & $0.529\pm 0.134$ & $1.890\pm 0.529$ & $0.547\pm 0.035$ \\
 & CLAM & $1.411\pm 0.304$ & $0.585\pm 0.080$ & $1.369\pm 0.143$ & $0.553\pm 0.139$ & $3.313\pm 2.515$ & $0.665\pm 0.144$ \\
 & MICO-MIL & $1.597\pm 0.422$ & $0.503\pm 0.149$ & $1.367\pm 0.042$ & $0.567\pm 0.163$ & $8.440\pm 11.374$ & $0.630\pm 0.104$ \\
 & CDP-MIL & $1.080\pm 0.201$ & $0.497\pm 0.189$ & $1.438\pm 0.432$ & $0.496\pm 0.250$ & $1.187\pm 0.265$ & $0.612\pm 0.028$ \\
 & OTSurv & $1.731\pm 0.064$ & $0.550\pm 0.058$ & $1.551\pm 0.348$ & $0.537\pm 0.051$ & $2.961\pm 2.529$ & $0.586\pm 0.189$ \\
 & MMP-OT & $1.805\pm 0.621$ & $0.549\pm 0.141$ & $1.317\pm 0.388$ & $0.576\pm 0.127$ & $2.347\pm 1.228$ & $0.574\pm 0.055$ \\
 & GlowSurv (Ours) & $2.050\pm 0.266$ & $0.633\pm 0.058$ & $2.104\pm 0.309$ & $0.606\pm 0.077$ & $3.570\pm 0.904$ & $0.645\pm 0.142$ \\
\hline\hline
\end{tabular}%
}
\end{table*}

\subsection{Exploratory Risk Stratification and Three-Year AUROC}
\label{sm_exploratory_comparison}

In addition to the primary discrimination metrics reported in the main paper, Table~\ref{tab:glowsurv_exploratory} presents hazard ratios (HRs) and three-year AUROC for the same TCGA cohorts and survival endpoints. HRs describe the association between predicted risk groups and survival outcomes, while three-year AUROC assesses discrimination at a longer prediction horizon. Log-rank tests were also conducted to assess risk-group separation; their $p$-values are not averaged or included in the table. GlowSurv attains the highest mean three-year AUROC in nine of the fifteen cohort--endpoint combinations, including all three endpoints in TCGA-KIRC, although other methods perform better in several settings. These additional results are exploratory and are not used to make formal claims of statistical superiority.

\section{Details of Ablation Study}
\label{sm_ablation}

We examine the contributions of the three GlowSurv components, the number of morphological prototypes, and the strength of geometric guidance. The experiments cover the five TCGA cohorts and three survival endpoints (OS, PFS, and DFS) reported in the main paper. Unless explicitly varied, the architecture and optimization settings follow Appendix Sec.~\ref{sm_experiments}. The aggregated results are reported in Table~2 of the main paper; no additional result tables are reproduced here.

\subsection{Module Ablation Configurations}
\label{sm_ablation_modules}

The module ablations progressively modify the patient-level representation while retaining a scalar Cox risk prediction objective. The ABMIL comparator replaces the proposed architecture with conventional gated-attention aggregation and therefore serves as a reference without PPGC, GWST, or GeoSFM; it is not an isolated removal of PPGC. The \emph{w/o GWST \& GeoSFM} configuration retains PPGC-based patient-specific prototype aggregation but excludes both the geometric and flow branches. In \emph{w/o GeoSFM}, the PPGC and GWST components remain active, including relational transport and the geometric auxiliary objective, while the flow branch is removed. Conversely, \emph{w/o GWST} retains PPGC and the entropic-transport-based conditional flow-matching branch, but removes the GW geometric branch and its relational guidance. The full model combines all three components, with the GW coupling contributing to the transport endpoints used by GeoSFM.

The full model achieves mean C-indices of $0.689$, $0.663$, and $0.703$ for OS, PFS, and DFS, compared with $0.640$, $0.615$, and $0.640$ for ABMIL. Removing GWST reduces these values to $0.673$, $0.638$, and $0.664$, while removing GeoSFM yields $0.675$, $0.638$, and $0.667$. Removing both branches gives $0.676$, $0.641$, and $0.662$. These comparisons indicate that prototype aggregation alone does not account for the full model's performance and that the geometric and flow components provide complementary prognostic information. The gains are not uniform across every metric: for example, \emph{w/o GeoSFM} attains a higher one-year OS AUROC than the full model ($0.733$ versus $0.721$).

\subsection{Sensitivity to Prototype Number}
\label{sm_ablation_prototypes}

We vary the number of patient-specific prototype queries and shared reference prototypes jointly, using $P\in\{8,16,24\}$ while keeping their feature dimension fixed. Thus, changing $P$ adjusts the granularity of both the patient morphology summary and its population-level reference, as well as the size of the associated transport plans. All other components remain enabled.

Increasing $P$ from 8 to 16 improves the mean C-index from $0.668$ to $0.689$ for OS, from $0.646$ to $0.663$ for PFS, and from $0.669$ to $0.703$ for DFS. Increasing the count further to 24 yields small additional gains for OS ($0.691$) and DFS ($0.706$), but a lower PFS C-index ($0.657$). The $P=16$ configuration also achieves a higher one-year DFS AUROC than $P=24$ ($0.749$ versus $0.742$). We therefore use 16 prototypes as a balanced setting rather than claiming that it is optimal for every endpoint and metric.

\subsection{Sensitivity to Geometric Coupling Strength}
\label{sm_ablation_alpha}

We vary the coefficient $\alpha\in\{0,0.05,0.1,0.2,0.5\}$ in the convex combination of entropic and GW transport plans defined in Eq.~\eqref{eq:guided_transport}. The coefficient controls how strongly the GW relational correspondence influences the endpoints of GeoSFM. Importantly, $\alpha=0$ disables GW guidance of these endpoints but \emph{does not} remove the GWST branch or its geometric objective; it is therefore distinct from the \emph{w/o GWST} ablation. For nonzero coefficients, the guidance weight increases to its specified value during the initial five training epochs, as described in Appendix Sec.~\ref{sm_gwst}.

With $\alpha=0.05$, the full model obtains a DFS C-index of $0.703$ and one- and two-year DFS AUROCs of $0.749$ and $0.726$, respectively, compared with $0.664$, $0.706$, and $0.687$ at $\alpha=0$. Stronger guidance is beneficial for certain individual measures: $\alpha=0.5$ produces a slightly higher OS C-index ($0.691$ versus $0.689$), and $\alpha=0.1$ produces a slightly higher PFS C-index ($0.664$ versus $0.663$). Nevertheless, increasing $\alpha$ does not consistently improve discrimination across endpoints. We adopt $\alpha=0.05$ to retain a modest contribution from relational geometry while preserving the feature-based entropic correspondence in the flow endpoints.

\section{Details of Robustness Evaluation}
\label{sm_robustness}

\subsection{External Validation Protocol}
\label{sm_external_protocol}

We assess the cross-cohort generalization of GlowSurv on three independent Clinical Proteomic Tumor Analysis Consortium (CPTAC) cohorts: clear cell renal cell carcinoma (CCRCC), head and neck squamous cell carcinoma (HNSCC), and lung adenocarcinoma (LUAD). For each cohort, the models trained on the corresponding TCGA cancer type are applied directly to CPTAC, without parameter updates or adaptation using external outcome labels. We evaluate overall survival (OS) and progression-free survival (PFS) separately, resulting in six external prognostic tasks. All available histology slides belonging to an eligible patient are aggregated for patient-level risk prediction. Follow-up times recorded in days are converted to months using $365.25/12$ days per month. The evaluation metric is the patient-level concordance index (C-index), and the results are summarized as mean $\pm$ standard deviation. The cohort inventories and the general evaluation protocol are described in Appendix Sec.~\ref{sm_datasets} and Appendix Sec.~\ref{sm_metrics}, respectively.

\subsection{Cross-Cohort Generalization Results}
\label{sm_external_results}

Table~\ref{tab:sm_external_cptac} reports the external C-index of GlowSurv and nine competing MIL methods. GlowSurv achieves the highest C-index in three of the six tasks and ranks among the top two methods in five tasks. Its unweighted mean C-index across the six tasks is $0.6101$, compared with $0.5431$ for the next-best method, CLAM. The results vary by cancer type and survival endpoint.

\begin{table*}[!htbp]
\centering
\caption{External validation on three CPTAC cohorts for overall survival (OS) and progression-free survival (PFS). Values are C-index (mean $\pm$ standard deviation).}
\label{tab:sm_external_cptac}
\setlength{\tabcolsep}{4pt}
\renewcommand{\arraystretch}{1.13}
\resizebox{\textwidth}{!}{%
\begin{tabular}{l|cc|cc|cc}
\hline\hline
\multirow{2}{*}{Method} & \multicolumn{2}{c|}{CPTAC-CCRCC} & \multicolumn{2}{c|}{CPTAC-HNSCC} & \multicolumn{2}{c}{CPTAC-LUAD} \\
\cline{2-7}
 & OS & PFS & OS & PFS & OS & PFS \\
\hline\hline
MaxMIL & $0.481\pm 0.052$ & $0.473\pm 0.014$ & $0.453\pm 0.036$ & $0.585\pm 0.019$ & $0.425\pm 0.006$ & \textbf{$0.502\pm 0.039$} \\
ABMIL & $0.576\pm 0.051$ & $0.539\pm 0.011$ & $0.469\pm 0.019$ & $0.563\pm 0.020$ & $0.545\pm 0.016$ & $0.477\pm 0.030$ \\
TransMIL & $0.666\pm 0.009$ & $0.562\pm 0.017$ & $0.436\pm 0.016$ & $0.518\pm 0.060$ & $0.515\pm 0.006$ & $0.440\pm 0.037$ \\
DSMIL & $0.553\pm 0.018$ & $0.605\pm 0.008$ & $0.467\pm 0.009$ & $0.494\pm 0.045$ & $0.496\pm 0.012$ & $0.430\pm 0.017$ \\
CLAM & $0.635\pm 0.020$ & $0.572\pm 0.022$ & $0.446\pm 0.029$ & $0.589\pm 0.015$ & $0.545\pm 0.019$ & $0.472\pm 0.007$ \\
MiCo-MIL & $0.605\pm 0.062$ & $0.556\pm 0.053$ & $0.448\pm 0.028$ & $0.555\pm 0.087$ & $0.519\pm 0.029$ & $0.435\pm 0.023$ \\
cDP-MIL & $0.450\pm 0.015$ & $0.497\pm 0.008$ & \textbf{$0.551\pm 0.012$} & $0.467\pm 0.054$ & \textbf{$0.627\pm 0.008$} & $0.482\pm 0.010$ \\
OTSurv & $0.611\pm 0.039$ & $0.576\pm 0.056$ & $0.451\pm 0.020$ & $0.592\pm 0.026$ & $0.529\pm 0.010$ & $0.464\pm 0.007$ \\
MMP-OT & $0.539\pm 0.037$ & $0.588\pm 0.055$ & $0.421\pm 0.007$ & $0.559\pm 0.027$ & $0.536\pm 0.023$ & $0.457\pm 0.011$ \\
\hline
\textbf{GlowSurv (Ours)} & \textbf{$0.740\pm 0.035$} & \textbf{$0.744\pm 0.040$} & $0.502\pm 0.042$ & \textbf{$0.644\pm 0.031$} & $0.543\pm 0.017$ & $0.488\pm 0.008$ \\
\hline\hline
\end{tabular}%
}
\end{table*}

On CPTAC-CCRCC (corresponding to TCGA-KIRC), GlowSurv achieves C-indices of $0.7395\pm0.0351$ for OS and $0.7440\pm0.0396$ for PFS, consistent with the results reported in the main paper. These exceed the strongest competing methods, TransMIL for OS ($0.6661$) and DSMIL for PFS ($0.6048$), by $0.0734$ and $0.1392$, respectively. GlowSurv also achieves the highest C-index on CPTAC-HNSCC PFS ($0.6440\pm0.0307$), outperforming the strongest baseline, OTSurv ($0.5922$), by $0.0518$. These three tasks account for the first-place results of GlowSurv in the external comparison.

External discrimination nevertheless depends on the cohort and endpoint. On HNSCC OS, GlowSurv ranks second but attains a C-index of $0.5022$, indicating limited absolute discrimination despite its relative ranking. On LUAD OS, it achieves $0.5425$ and ranks fourth. LUAD PFS is particularly challenging for the entire comparison: the highest C-index among all ten methods is only $0.5016$ (MaxMIL), while GlowSurv achieves $0.4881$ and ranks second. Thus, the relatively high rank on LUAD PFS should not be interpreted as reliable prognostic discrimination. Overall, the results support the competitive cross-cohort transferability of GlowSurv, particularly on CCRCC and HNSCC PFS, while highlighting the remaining challenges of generalization to certain external endpoints.

\section{Additional Interpretability and Geometry Analysis}
\label{sm_interpretability}

This section describes the procedures used to generate the interpretability visualizations in Fig.~2. All analyses use the trained GlowSurv model with 16 prototypes and a GW guidance coefficient of $\alpha=0.05$. The visualizations characterize model behavior rather than establish histopathological causality.

\subsection{Attention-based Morphological Visualization}
\label{sm_attention_vis}

For the representative TCGA-KIRC and TCGA-LUAD slides in Fig.~2(A), patch importance is obtained from the gated-attention component of PPGC. Each pre-extracted patch feature is passed through the trained input projection and gated-attention scorer. The resulting logits are normalized by a single softmax across all available patches in the slide, rather than independently within processing chunks. The attention map overlays the patch coordinates on a whole-slide thumbnail; colors encode within-slide percentiles of the attention weights, while regions without sampled patch coordinates remain uncolored. Representative patches are retrieved by descending attention weight and cropped from the original WSI using their recorded level-0 coordinates. Physical scale bars use the scanner's micrometers-per-pixel metadata. For visualization, attention is computed over the full available slide bag. These weights describe the PPGC aggregation mechanism and should not be interpreted as direct attribution of the final Cox risk score.

\subsection{Patient-level Geometric Flow Visualization}
\label{sm_flow_vis}

Figure~2(B) illustrates patient-level GeoSFM trajectories for TCGA-HNSC and TCGA-STAD. The actual source states and the three Euler updates are recorded from the trained model without modifying its forward computation. At each integration time, the 16 prototype states are averaged to obtain a patient-level trajectory point. The coupling-weighted target $Y_i=\Pi_i^{\mathrm{guided}}R$ is projected separately from the integrated endpoint; the latter is not constrained to coincide exactly with the target. For each cohort, the trajectory points and target centroids are jointly projected into three dimensions using one unsupervised UMAP fit (15 neighbors, minimum distance $0.15$, Euclidean metric). Outcome colors are assigned independently of the model predictions: death within 24 months versus observed survival beyond 24 months. Patients censored at or before 24 months are omitted because their binary status at that horizon is unknown. Thus, the trajectories depict learned geometric dynamics and retrospective outcome-associated patterns, rather than a supervised separation in the visualization space.

\subsection{Prototype Trajectories and Risk Ranking}
\label{sm_prototype_vis}

Figure~2(C) examines the 16 individual prototype trajectories in two representative TCGA-LIHC patients, one from each known 24-month overall-survival group. To display five evenly spaced times $t\in\{0,0.25,0.5,0.75,1\}$, the learned velocity field is integrated with a supplementary 12-step Euler discretization, rather than the three steps used for routine inference. All prototype states and transport targets are projected with a common unsupervised two-dimensional UMAP fit. Only the displayed displacement from each prototype's projected source is multiplied by $7.5$; this display scaling does not modify the underlying states or risk scores. The supplementary 12-step integration is distinct from the three-step discretization used for routine inference. Consequently, the displayed distances should not be read as quantitative measures of convergence.

To examine risk ordering along the flow, the intermediate prototype states are averaged and passed through the trained GeoSFM output projection, fusion module, and Cox risk head, while the patient and GW representations are held fixed. Patients are ranked by these intermediate risk scores at the same five times, with rank one denoting the highest predicted risk. The AUROC annotations are calculated as binary discrimination of death by 24 months among patients whose 24-month outcome is known, using the same eligible patients at every time point. They are exploratory fixed-horizon AUROCs, not inverse-probability-of-censoring-weighted time-dependent AUROCs. Intermediate-state predictions are used solely for visualization and do not constitute separately trained prognostic models.

\subsection{Morphological Prototype Correspondence}
\label{sm_correspondence_vis}

Figure~2(D) relates patient-specific prototypes $Z$, shared reference prototypes $R$, and transported targets $Y$ to observed LUAD patches. Let $A\in\mathbb{R}^{N\times P}$ denote the PPGC patch-to-prototype weights, normalized over the $N$ patches for each prototype, and let $T=\Pi^{\mathrm{guided}}\in\mathbb{R}^{P\times P}$ denote the complete soft transport plan. The model's actual flow target is $Y=TR$, without row-wise mass renormalization. Since only $Z$ has native patch-assignment weights, patch correspondence for $R$ and $Y$ is derived by transport-based backprojection:
\begin{equation}
\begin{aligned}
S_Z &= A,\\
S_R &= \operatorname{colnorm}(AT),\\
S_Y &= \operatorname{colnorm}\!\left(S_R\,\operatorname{rownorm}(T)^{\top}\right),
\end{aligned}
\label{eq:sm_prototype_backprojection}
\end{equation}
where $\operatorname{colnorm}$ and $\operatorname{rownorm}$ normalize the corresponding matrix axes to unit sums. All 16 prototypes and the full $16\times16$ transport plan are retained in these calculations. For display, a one-to-one assignment based on transport mass aligns the ordering of reference prototypes with patient prototypes; it does not replace the underlying soft coupling. Three representative correspondence tracks are selected using differences among their patch distributions, and example patches are ranked by the corresponding backprojected scores subject to image-quality and redundancy filters. These patches are retrieved from the observed WSI, not synthesized from prototype vectors. In particular, $S_R$ and $S_Y$ describe derived patch provenance rather than additional attention heads or direct visual reconstructions of $R$ and $Y$.

\section*{References}

\noindent
[1] Richard J. Chen, Tong Ding, Ming Y. Lu, Drew F. K. Williamson,
Guillaume Jaume, Bowen Chen, Andrew Zhang, Daniel Shao,
Andrew H. Song, Muhammad Shaban, et al.
Towards a general-purpose foundation model for computational pathology.
\textit{Nature Medicine}, 2024.

\medskip
\noindent
[2] Bradley Efron.
The efficiency of Cox's likelihood function for censored data.
\textit{Journal of the American Statistical Association},
72(359):557--565, 1977.

\medskip
\noindent
[3] Frank E. Harrell Jr., Robert M. Califf, David B. Pryor,
Kerry L. Lee, and Robert A. Rosati.
Evaluating the yield of medical tests.
\textit{JAMA}, 247(18):2543--2546, 1982.

\medskip
\noindent
[4] Patrick J. Heagerty, Thomas Lumley, and Margaret S. Pepe.
Time-dependent ROC curves for censored survival data
and a diagnostic marker.
\textit{Biometrics}, 56(2):337--344, 2000.

\end{document}